\documentclass[manuscript,screen,nonacm,acmtog]{acmart}

\usepackage{multirow}

\usepackage{caption}

\usepackage[table]{xcolor}

\AtBeginDocument{%
  }

\setcopyright{none}

\begin{document}

\title{Target-Sensitive Interpersonal Animation Generation}

\author{Sinan Sonlu}
\email{sinan.sonlu@bilkent.edu.tr}
\orcid{0000-0002-9743-6833}
\affiliation{%
  \institution{Department of Computer Engineering, Bilkent University}
  \city{Ankara}
  \country{T\"{u}rkiye}
}

\author{U\u{g}ur G\"{u}d\"{u}kbay}
\email{gudukbay@cs.bilkent.edu.tr}
\orcid{0000-0003-2462-6959}
\affiliation{%
  \institution{Department of Computer Engineering, Bilkent University}
  \city{Ankara}
  \country{T\"{u}rkiye}
}

\renewcommand{\shortauthors}{Sonlu and G\"{u}d\"{u}kbay}

\begin{abstract}
Expressing personality is crucial in human animation to achieve realism and enhance communication. We focus on interpersonal animations depicting target-sensitive actions, such as handshakes, to build a data-driven model for personality-based dyadic motion synthesis. However, since datasets with personality annotations are rare, we first introduce personality labels to a subset of animations from well-known datasets with high style variance. To this end, we conduct a user study in which participants rate the animation samples based on their perceived personality. We define a set of motion parameters based on distances, angles, and volumes calculated across different combinations of body joints. Then, we identify the motion parameters that influence personality expression through an in-depth correlation analysis. These motion parameters influence the expression of personality in our generative model. We build a transformer-based generative autoencoder that takes as input the previous and current poses of a secondary agent, along with the previous pose and the desired personality of the main agent, and outputs the main agent's current pose that expresses those traits. We train this system using dyadic motion samples to learn semantic actions, and we also use a randomly selected personality sample to learn to replicate different personality styles based on their motion parameters. We evaluate the generative model by synthesizing motions in which the main agent exhibits different personality traits. The results suggest that our approach can have a significant effect on perceived extraversion and agreeableness; its influence on the remaining factors is limited, likely due to the secondary agent's motion. Consequently, the resulting model can effectively generate personality-specific poses over time but shows less variety at different motion speeds.

\end{abstract}




\maketitle

\section{Introduction}
\label{intro}

Living beings exhibit interrelated behavioral, cognitive, and emotional patterns due to genetic and environmental factors~\cite{zwir2020uncovering}. Personality examines these patterns in terms of their causes and common aspects that emerge in behaviors. While animals, too, express personality traits~\cite{briffa2010animal}, humans have a much deeper and more varied interaction of personality~\cite{gosling1999personality}. Nonverbal communication cues in humans differ from those in animals due to physiological differences; for example, certain animals use facial expressions resembling the human smile, but in primates, this expression is associated with fear rather than happiness~\cite{de2011animal}. This study focuses exclusively on human personality. Specifically, we focus on generating interpersonal animations that convey nonverbal personality cues.

Interpersonal motion encompasses human movements resulting from communication between at least two individuals. This category excludes actions resulting from object interaction, locomotion, or biological phenomena such as breathing and sleeping. Although these other action categories also include personality cues, they involve different parameters and rules and are thus outside the scope of this study. For example, the human walk is highly expressive, and various gait features can signal health conditions~\cite{cicirelli2021human} or personality variations~\cite{sun2018relationship}. However, since walking involves active leg involvement, the parameters that affect personality perception differ significantly from those in everyday social actions. Movement features, such as arm and leg swing, are much more dominant in walking~\cite{wen2022reliability} in contrast to stationary communicative actions, where hand~\cite{wang2016assessing} and head~\cite{subramanian2013relationship} related features are more prominent. This work focuses on the actions that involve limited locomotion; the animation can involve a small walk to approach the target agent for handshaking, or can include minor changes in the root position during speech gestures, but any expressive group dynamics like proximity~\cite{guy2011simulating} are not considered among the motion features for personality expression.

Interpersonal actions may or may not involve physical contact between the individuals. The actions that do not involve contact primarily include gestures used in nonverbal communication. While some gestures have symbolic meaning, most serve to accompany speech~\cite{wagner2014gesture}. Co-speech gestures can add a layer of communication, expressing an individual's feelings about the speech. Momentary micro gestures could reveal deception~\cite{crockett2020automated} or emotional stress~\cite{chen2023smg} during speech. The posture and actions of the body can signal emotions~\cite{dael2012emotion} and personality~\cite{smith2017understanding}; these two concepts are closely related~\cite {akber2024personality}. Personality examines long-term behavioral patterns, whereas emotions primarily arise in response to the environment and have a short-term impact.

Actions involving physical contact often have culturally established symbolic meanings, such as a handshake or a high-five. Other types of interpersonal actions with contact can involve a physical goal, such as carrying or pushing someone, or aim to express affection, as in a hug. It is worth noting that actions involving contact can vary dramatically, and using a single approach across all action categories is challenging. For example, to synthesize a hugging action between two agents, full-body awareness~\cite{zhao1994interactive} is required; the rigid bodies representing the agents' limbs should not exhibit self- or interpenetrating collisions that would undermine realism. However, the raw animation data stores only skeletal configurations and lacks information on body proportions. Generating such actions plausibly requires using body models for the agents and simulating limb collision avoidance during training~\cite {scimmi2018multiple}, which can create a bottleneck for data-driven models.

This study limits the motions to target-sensitive interpersonal animations where a single target influences the main agent's movements. We aim to generate an animation of the main agent based on the motion of a secondary agent. In this case, the secondary agent serves as a target for the generated motion, either orienting the main agent towards it or causing it to make contact with it. For example, generated co-speech gestures could target the secondary agent's root position, or generated handshaking animations could target the secondary agent's hand position in time. We exclude multi-target actions, such as speech gestures involving more than one listener, in which the main agent's focus occasionally shifts~\cite{lee2023multimodal}. Generating such motion requires inputting animations of multiple characters, and training such a system necessitates appropriate multi-party interaction data.

Recording interpersonal actions with contact is challenging due to overlaps between the limbs of the interacting parties. Consequently, datasets that focus on physical contact between characters are less common than those that focus on general actions. As a result, we limit our physical contact to two categories: handshakes and high-fives. For general actions that do not require contact, we follow a non-contact training approach. An idle listener can accompany any conversational action without requiring a specific contact; for this purpose, the listener is positioned within an acceptable distance of the main agent and aligned with the agent's root direction. This behavior allows both contact-constrained actions and non-contact single-agent actions to use the same pipeline that takes the secondary agent's movement as input to drive the generated animation.

Since personality-annotated animation samples are scarce, we use single-agent animations during dyadic action training to leverage the diversity of such datasets. Most datasets that focus on dyadic actions do not include diverse movement styles and often focus on the action and interpersonal constraints. For example, the InterGen~\cite{liang2024intergen} dataset focuses on generating dyadic motion from text and on accurately establishing contact points between the agents. Although the dataset offers a diverse range of interaction categories, it lacks style variance, as it does not include multiple takes of the same action by different actors or with varying acting styles.

A different dataset, Inter-X~\cite{xu2024inter}, which we use to train our interpersonal motion synthesis model, includes multiple takes of the same action performed by subjects with diverse personalities. Still, since the animations are not acted out, the personality-related variance is low. Furthermore, they do not aim to cover the entire personality range; instead, they record only the subjects' self-reported personalities; consequently, certain common personality types are better represented, while some rare combinations are underrepresented. As a result, we utilize the single-agent animation samples from the Bandai~\cite{kobayashi2023motion} and ZeroEGGS~\cite{ghorbani2022zeroeggs} datasets during training to introduce personality-based variance. However, since these datasets do not contain dyadic animations and differ in action categories, we design our loss functions to learn only the motion parameters that influence the personality aspect of motion.

To learn the personality aspect of motion, we first investigate the movement features that determine the perceived personality. To this end, we derive motion parameters from various measurements that can be computed across body poses. Our motion features include distances between specific joint pairs, angles resulting from consecutive joint trios, speed and acceleration of individual joints, and volumes of the Convex Hull of a subset of joint positions. We conduct a user study to annotate Bandai and ZeroEGGS samples based on their perceived traits, following the Five-Factor Model (FFM)~\cite{digman1990personality} of personality. Then, we analyze correlations between our movement parameters and personality factors to develop a set of motion descriptors that strongly influence personality perception. Our personality-based motion parameters provide a method for accurately estimating and replicating specific personality types without replicating the motion content.

For example, in a waving action, one may wish to employ the overall personality style of another animation, such as an extraverted walking motion, in which the figure exhibits an energetic movement style. Generating the extraverted waving action requires replicating certain aspects of the aforementioned walking animation; however, if we copy the action for each joint, we would lose the original semantic content. We aim to modify the input animation based solely on its personality style, without altering its semantic content. Our personality-based motion features help replicate the personality without copying the semantic motion. The minimality of the features prevents the resulting system from learning to replicate animations based on their personality; instead, the motion content is dictated by the input motion and adjusted to express the desired personality using our motion parameters.

\section{Background}


Our interpersonal animation synthesis model generates the main agent's motion from the secondary agent's motion. We group human motion into three categories based on interaction rules, which influence the input parameters of the data-driven solution.

\subsection{Self Interaction Motion}

This category includes motion that does not involve any other human or object. For example, actions such as sleeping or stretching do not require a secondary target to perform the related motion. The movements of the self may or may not involve any self-contact; for example, a thinking motion accompanied by head-scratching would require an action target, but since the target is already included in the body of the self, no external information is needed.
    
Generating pose-based \textit{Self Interaction Motion} requires only the target animation frame; the network can then learn the motion's intertwined structure from the skeletal structure. For example, the jumping action starts with a specific limb configuration determined by the current time in the animation.
    
\subsection{Object Interaction Motion}

This category includes interaction with a non-human body, typically a non-living object that can be moved or transformed through motion. For example, actions like eating or carrying require an external target object whose state changes due to the action; the action is directed at the object's position, and the object's reaction results from physical laws. The related object may not move or change after the action; for example, if a person tries to push a wall and it remains unaffected, such actions are still examined in this category because they require an external target. In this case, the external object does not move on its own or in accordance with known physical laws, so it cannot be determined from the environment's given state. We include locomotion in this category since the object's state, in this case, the environment, is the external immobile body that the person interacts with.
    
Generating \textit{Object Interaction Motion} requires inputting the object's starting position and the physical qualities (size, shape, weight, friction, etc.) in addition to the target animation frame. The network could involve a physics simulation to determine the object's position in the generated animation frame. For simplicity, the object can be attached to a body limb during movement; for example, while holding a glass, the motion is minimally affected by the object's physical state and can be assumed to move together with the hand. The network should output the object's current position and state, along with the generated body configuration. The object's current state could involve a complex geometric representation for deformable objects.

\subsection{Human Interaction Motion}

Motions in this category include interaction with a human body that is not directly affected by the self-action. Movements such as handshaking or hugging involve actions from both parties, but the rules of the interaction are only partially determined by physics. In this case, the main driving force is the social rules governing the interaction, and the other person involved in the action need not follow a specific pattern. For example, while one person extends a hand, the other can either join the handshake or decline by performing a different action. The actions of this category may or may not involve contact. For example, a high-five requires brief contact between the hands of both parties at a specific moment; by contrast, hand gestures during speech are directed at a specific target (the other person) but do not involve any contact.

Generating \textit{Human Interaction Motion} can be considered in two different ways. We can generate the motion of both parties by inputting the target animation frame; the animation time determines the current poses of both bodies. The more interesting concept is generating self-animation to accompany another person's actions. In this case, to generate the self's current pose, we must input the other body's current limb configuration. This configuration includes the other person's joint positions and rotations. We also need the target animation frame since time can drive the action. Suppose a touch action where the other person stands still; the other person's current pose alone is not enough to determine the self's generated pose; we also need to know the current time of the motion.

This study focuses on the third category of motion, specifically conversational actions during interpersonal interaction. Such motion encompasses actions of symbolic meaning in communication, such as a handshake, high-five, or wave, as well as co-speech gestures displayed during conversations, with or without a connotation. The talking motion could involve multiple targets, such as an audience; this work focuses only on talking animations between two sides. Similarly, certain dyadic motions can apply to more than two individuals, which falls outside the scope of this work. For example, a hug could involve more than two people, requiring the generated motion to consider multiple constraints.

\subsection{Target-sensitive Motion}

We consider a use case in which the generated motion should accompany an input animation. The movement of the other human (secondary agent) is predefined and will not change as a result of the generated motion. The generated self-motion (main agent) should satisfy the social rules of the desired interaction. Additionally, the generated motion should express the target personality traits within the limits of the interaction. That is, without breaking the original content of the motion. For example, a walking motion should not turn into a run to alter its personality; however, it could become a more energetic or sudden walk.

We identify the main agent's motion as \textit{target-sensitive}, since the generated movements should comply with existing motion in certain target positions. In other words, the joint positions of the secondary agent act as targets to interact with for the main agent; the generated motion should be sensitive to these targets, and it should follow the social rules determined by the training examples, such as the distance between the main agent's and secondary agent's hands during a handshake motion. Note that, rather than using the full volume of the agents' bodies, we focus on a solution based on the skeletal animation to simplify the problem; any self- or in-between collisions are ignored. A solution that accounts for the rigid bodies of the limbs should use volumetric agents, which dramatically increase the number of parameters.

Given an input animation for the secondary agent, we list the desired qualities for the generated main agent motion as follows:

\begin{itemize}
    \item The generated motion should perform the target action category. For example, if the input motion is a handshake, the generated motion should also include handshake-related movements. This behavior requires the generated motion to adhere to the interpersonal constraints of the input animation, which is a list of features that describe the relative distances and angles between the limbs of both parties.
    \item The generated motion should express the target personality traits using non-verbal cues related to our motion parameters. Since we follow a data-driven approach, the available animation samples that perform the same action vary slightly in their execution. Among samples of the same action, specific animations express motion features that support the desired traits; the generated motion should resemble animations with motion features corresponding to those traits. However, the expressivity of each motion category varies; actions with more restrictive rules have less room to express personality and thus differ in their ability to do so.
    \item The generated motion should appear natural and human-like. For example, there should be no physically impossible poses, and the limbs' speed should match the motion capture samples from the available datasets.
    \item The generated motion should have a natural flow when interpolated, which requires us to input the previous pose of the main agent to synthesize the current pose. Consequently, the resulting system requires an initial pose for the main agent to initiate the sequence, which we obtain from the first frame of the main agent's ground-truth motion.
\end{itemize}

Since dyadic motion datasets are more limited than generic motion datasets that include \textit{Self Interaction Motion}, we also use single-character animations where applicable. For example, co-speech gestures of monologues can be matched with idling or listening animations for the other character. Furthermore, the personality literature on nonverbal movement cues applies to all three motion categories and can be examined together. To this end, our neural model employs a personality loss function to learn to replicate any motion sample using its personality-based motion parameters, thereby capturing the stylistic motion choices of various personality types.

\section{Background and Related Work}

This section provides background on computer animation and animation design, including various approaches to crafting it. We include references to studies that aim to generate expressive animation, with and without personality. We also mention a subset of publicly available human motion datasets, including those used in this study.

\subsection{Computer Human Animation}

Computer-human animation models human motion as a series of predefined poses, interpolated in real time using a hierarchical skeletal model~\cite {multon1999computer}. Although the animation's poses, or keyframes, can be designed manually, motion capture techniques usually ease this labor-intensive process~\cite{herda2000skeleton}. Motion capture can use special suits worn by actors~\cite{yahya2019motion}. This equipment may use optical tracking or gyroscopic sensors to capture limb position or rotation. Recent approaches to motion capture use image data directly with deep neural networks~\cite{vafadar2022assessment}. One problem with methods that use two-dimensional input data to extract motion is the lack of depth information. Overlapping limbs or movements perpendicular to the camera axis are difficult to reconstruct. To this end, the use of depth cameras~\cite{shafaei2016real} or multiple-camera setups~\cite{zhang2021lightweight} improves results, along with wearable sensors~\cite{li2021real}.

The captured motion is usually noisy and requires additional steps to clean it~\cite{aristidou2018self}. Usually, filtering is applied to reduce jitter caused by occasional capture errors~\cite{skogstad2013filtering}. Recent approaches utilize neural networks for such denoising tasks~\cite{holden2018robust}. While this cleaning stage produces more fluent motion, it could also remove certain micro-gestures that emerge spontaneously in everyday movements~\cite{chen2023smg}. Consequently, more accurate motion-capture methods are always desirable. The captured animations usually contain a keyframe at each frame; thus, the poses can be played one after the other without interpolation. Still, the resulting motion can benefit from interpolation when increasing the frame rate, typically 30 or 60 frames per second (fps).

The computer graphics community is interested in realistically representing human motion to enable easy variation generation. While motion capture techniques enable fine control over motion design, they remain labor-intensive and lack an easy-to-edit workflow. For example, each keyframe in a captured walk cycle needs to be adjusted to change the arms' motion as they hold an object with both hands. The pose of the hands and the related joints can be copied from other motions, but this could cause the combined motion to look unnatural. An algorithmic approach is required for creating plausible motion.

\subsection{Animation Design}

Traditionally, human animation used heuristic formulas to determine the body pose~\cite{bruderlin1994procedural}. For example, carefully inspecting the human walk cycle reveals the geometric nature of the limbs in action. Procedural motion generation techniques involve creating rules that produce specific animations; different algorithms are required to generate motions for various actions. While procedural motion enables changing parameters to create variation or emotion~\cite{lin2009evaluating}, the resulting motion often appears robotic due to its rule-based nature. The most significant disadvantage of the rule-based procedural motion is that it is difficult to model spontaneous human movements as geometric equations.

Recent data-driven approaches leverage statistical methods, deep neural networks, and large datasets to learn common aspects of human motion. In contrast to the earlier procedural techniques, generative networks can learn loose rules that enable the synthesis of more human-like motion. Since the learned distributions are based on probabilities, these approaches can easily introduce variation into the synthesized motion. The models used differ based on the task. The most common human animation tasks include motion generation from textual descriptions, end-effector positions, noise, or an accompanying input animation; style transfer to express a specific action, emotion, or personality; and motion editing, where an existing animation is adjusted to satisfy certain constraints. These tasks mostly favor video games and conversational agents, but are also used in movie crowd simulations. For example, the crowd in a movie's background could use emotion-based motion generation to populate the scene with appropriate digital humans. The movements can portray fear or panic in a dangerous situation, or the crowd could portray more relaxed animations in a peaceful scene.

Crowd simulations require consideration of the agents' positional configuration, which can be based on attributes such as human relationships~\cite{okaya2011human}, physical strength consumption~\cite{xu2020emotion}, or panic level~\cite{rockenbach2018simulating}. The view distance of the crowd agents determines how much detail is needed in their body movements. When viewed from afar, the agents' positions are more prominent and require more attention. Body movement and facial animations are crucial for agents viewed up close. Especially for conversational agents, the plausibility of body movements is essential, as insufficient realism in digital characters produces an uncanny effect~\cite{geller2008overcoming}. Expressing personality traits helps ease such uncanny effects and make the animated characters likable~\cite{walters2008avoiding}. Due to this benefit, many works aim to express personality or emotions in animated characters to introduce realism and address uncanny artifacts~\cite{thomas2022investigating}.

Digital motion is represented as a series of interpolated keyframes, where each keyframe's pose typically represents an extreme of the corresponding movement. Different interpolation methods can cause keyframes to overshoot, such as bouncing, but this is uncommon and mainly occurs with non-human objects. Consequently, given continuous human motion, algorithms can extract keyframes to reduce storage requirements at the cost of fine detail~\cite{lee2008animation}. While reducing the number of keyframes to a threshold does not compromise animation quality, it is impossible to accurately represent specific actions with a limited number of keyframes; each movement requires at least two keyframes to define its start and end configurations. Using the bare minimum can result in robotic animation, with limbs moving only according to functionality, not style.

Four primary approaches are employed in digital animation: handcrafted, procedural, motion capture, and data-driven. While all techniques are still used and are suitable for specific scenarios, there is a shifting trend towards data-driven animation. However, it is essential to note that data-driven methods require input samples, which are typically animations created using a different approach, often employing motion capture techniques.

\subsubsection {Handcrafted Animation}
Handcrafted animation requires a specialist to define the key poses of animated objects over time, specifying their positions, rotations, and scales. While other modifiers, such as skew, can be applied to objects, the three mentioned above are sufficient for most realistic movements.

The designers usually set the starting and ending poses first, then adjust the intermediate poses by adding new keyframes on top of the interpolated ones. Each limb can have separate keyframes. For example, if the head needs to move only during a specific period, then it is sufficient to add keyframes to the head for that part of the animation, saving space.

Since handcrafted animation uses sparse keyframes, it uses less storage. One other advantage is that it enables complete control over the resulting animation. Consequently, handcrafted techniques are combined with the more recent approaches to fine-tune the output animations. A significant disadvantage of the handcrafted approach is that posing is done through complex, labor-intensive interfaces.

Some methods, such as Inverse Kinematics (IK), facilitate posing in handcrafted animation. Using IK, the designer does not need to consider each limb in motion; instead, they can create plausible poses by defining the limbs' end-effector positions. IK aims to form a connected configuration of the chain of limbs; additional joint constraints can be defined to achieve more realistic poses~\cite{ojeda2016effect}.

There are also attempts to create a physical representation of the articulated figure to make the posing process more intuitive~\cite{yoshizaki2011actuated}. However, even with such sophisticated tools, crafting realistic animation requires extensive knowledge of human motion and physics. Designers often use visual references when designing animations that replicate specific actions, and choosing which poses to include as keyframes remains challenging. Consequently, animation research always pursues novel ways to animate.

\subsubsection{Procedural Animation}
Procedural animation uses the mathematical principles underlying human motion to derive algorithms that represent actions as functions of time. The actions that procedural animation techniques can reproduce are often based on repetitive rules such as walking or running~\cite{bhatti2016procedural}. The rule-based animation is generally more suitable for animal motion~\cite{bhatti2013procedural}, where intricate details are not crucial.

People can easily perceive the uncanny features in human animation. While animal animations can produce an uncanny effect if not well handled~\cite{schwind2018there}, this effect is less pronounced than that of human motion. This effect is likely proportional to the viewer's familiarity with the animated entity; the higher the familiarity and expectation, the easier such uncanny effects are triggered ~\cite{manaf2019perceived}. Consequently, procedural techniques that produce more robotic motion are better suited to non-human characters and non-realistic animation~\cite{hamdan2015user}.

Procedural animation also includes generating motion for non-living entities, such as those used in fluid and explosion simulations~\cite{brochu2010bayesian}. This type of animation is often based on physical rules and can be produced by calculating the state of each particle under the effect. Such simulations are evaluated by how well they portray the corresponding phenomena, and their parametrization can yield stylistic variations. 

Procedural techniques can also drive the high-level decision control of animated characters~\cite{horswill2009lightweight}. In this case, characters portray predefined animations, but the system rules dictate when and how each animation is played. For example, a crowd simulation could determine the actors' positions, while a rule-based system controls which animation each character performs based on their personality and emotions~\cite{durupinar2015psychological}. Although early computer animation often used procedural techniques, current use cases for such animation are more limited, as it is challenging to design algorithms that produce realistic, generalizable motion. Procedural methods are often used to adjust existing motion samples in more recent studies~\cite{durupinar2016perform, sonlu2021conversational}.

\subsubsection{Motion Capture Animation}
Motion capture involves recording the movements of real people to digitally replicate their actions. There are many different techniques used in motion capture~\cite{moeslund2006survey}. The most common ones include wearing special clothing with motion sensors, such as accelerometers and gyroscopes, or using tracking devices. The motion sensors record changes in rotation and speed at specific locations on the body~\cite{faisal2019review}. Then, this information is replicated on an articulated figure as an animation. Optical motion capture techniques follow a similar approach. This time, one or multiple calibrated cameras record the subject's movements. Special markers are tracked during recorded motion and converted into 3D data using optical calculations.

More recent approaches utilize data-driven pose estimation for recorded videos, eliminating the need for specialized equipment and markers~\cite{desmarais2021review}. A key disadvantage of the optical methods is that the subject's limbs must be visible in the recorded image to produce accurate results. Consequently, multi-person interactions are difficult to capture using optical approaches. Moreover, if the recording is to be done in a constrained environment, such as low-light conditions or narrow spaces, sensor-based methods are preferred.

The most common technique for designing animations in the industry is motion capture~\cite{sharma2019use}. This approach enables motion designers to collaborate with actors to fine-tune the resulting animations to a high degree. Still, the captured motion may require additional steps to clean it and prepare it as a product~\cite{aristidou2018self}. Designers can manually introduce minor changes to the resulting motion; however, altering motion capture data requires significant automation, as it contains dense pose data.

\subsubsection{Data-driven Animation}
The most recent approach to animation design involves using neural generative models trained on previously captured motion samples. Note that deep models can also be trained using reinforcement learning~\cite{qin2022muscle}, in which case the configurations that achieve the training goals can be discovered without data. However, producing human-like results almost always requires realistic samples to imitate. Otherwise, reinforcement learning can exploit certain relationships to generate physically correct but non-human-like animations that satisfy the reward function~\cite{anand2019deep}. Using imitation learning by providing high-reward examples helps achieve both human-like and physically correct solutions with variation~\cite{xu2021gan}. For example, such agents can respond well to changes in terrain or environment and adapt with plausible behavior~\cite{lee2023locomotion}.

While reinforcement and imitation learning address the integration of physical constraints, training such models takes longer because the explored feature space is much larger. In contrast, solutions that utilize Generative Adversarial Networks~(GAN)~\cite{goodfellow2020generative} can converge faster and provide quicker inference. GAN-based motion synthesis networks enable action conditioning to generate the desired action based on semantic class labels~\cite{xu2023actformer}. Utilizing autoencoders for this task enables latent-space adjustments, allowing different motion categories to be blended to create more controlled variation~\cite{guo2020action2motion}. Another popular data-driven animation generation task is speech-driven co-speech motion synthesis~\cite{liu2024towards}. In this case, studies use motion recordings paired with speech and learn a mapping from speech signals to the corresponding body poses. Such studies are not only limited to body motion synthesis and can also generate the corresponding facial expressions and mouth animations~\cite{ling2023stableface} or head and eye movements~\cite{le2012live}.

The most recent solution to synthetic human motion is the diffusion-based models~\cite{ren2023diffusion}. Such models often use transformers to iteratively denoise input features, resulting in smooth animations. Human motion diffusion models are mainly text-guided, but can include additional mechanisms for learning physics-based relations~\cite{yuan2023physdiff}. For example, physical constraints can help address floating, foot sliding, and ground-penetration artifacts. Additionally, spatial constraints help guide the generated motion via an input trajectory or key frame locations~\cite{karunratanakul2023guided}. One key disadvantage of diffusion-based solutions is that they require longer inference times and more training samples than those that use GANs and autoencoders. Consequently, studies continue to utilize GAN-based models for human motion synthesis, which can produce results comparable to those of state-of-the-art diffusion models~\cite{amballa2025ls}. Unlike image generation tasks, human animation has a much smaller feature space, which may explain why simpler neural models can produce successful results.

Certain studies focus on dyadic human motion, particularly generating partner animations to accompany a given motion. For example, a transformer-based solution can synthesize a digital dance partner's pose in real time, given the user's current pose~\cite{wu2025transformer}. Not every dyadic motion synthesis task focuses on generating an accompanying animation; some studies aim to generate both sides of a dyadic motion given the action context~\cite{tanke2025dyadic}. While this task requires more parameters, it imposes fewer constraints and can produce highly variable output. In establishing a personality variance, having flexibility in motion is essential. For example, in a simple waving motion, if there is a small variance across training samples, the network may not create sufficient distinction among the outputs, and expressing different traits within the existing variance may be impossible. When we input the main agent's motion to generate an accompanying animation, we add further constraints that narrow the range of variation; thus, it becomes essential to use additional losses to ensure personality-based variation.

One advantage of utilizing the autoencoder architecture to represent motion is the possible manipulations in the latent space~\cite{tevet2022motionclip}. The latent space representation of motion can be transformed to generate stylistic variation. This approach is especially useful when using Variational Autoencoders~(VAE)~\cite{pinheiro2021variational}. Transformer-based VAE models that generate human animation can be conditioned on action categories to represent diverse motion~\cite{petrovich2021action}. Such models are also useful for motion estimation and compression~\cite{luo20203d}, and can learn multimodal representations for transforming input sequences~\cite{yan2018mt}. Conditional VAEs also support intention-guided motion generation, using end-effector positions to guide the agent to reach specific key frames~\cite{diomataris2024wandr}. To this end, the network can input the initial pose, the desired key frame, and the target position to generate a pose for the desired animation frame that smoothly interpolates towards the target position. One necessity for every data-driven motion generation system is that the output poses connect fluently. To this end, most studies use losses that prevent the model from generating poses that differ significantly from one frame to the next. Although such a loss results in smooth motion, it may also prevent the network from representing shaky motion, which could be required for certain personality traits.

Overall, data-driven animation synthesis is a relatively recent field in computer animation research, and its applications continue to evolve as novel datasets and generative neural models are developed. Style-, emotion-, and personality-based labeling of existing human motion samples helps enable controlled motion generation. 

\subsection{Personality Expression}

Numerous studies have investigated the relationship between perceived personality and various animation features. While body motion is a strong candidate for expressing personality, viewers can perceive personality traits from facial expressions, body shapes, voice, dialogue, clothing, and style. These attributes can be designed to express a particular personality style. This behavior is instrumental in scenarios where the agent avatar is generated from scratch. For example, an online customer service can utilize personality-driven avatar design to deliver a customized experience tailored to user needs. Users may find specific designs more approachable or easy to connect with based on their personality traits.

On the other hand, most animated films and video games use preexisting characters, and the industry's rules may not permit drastic alterations to their appearances. For example, a character may need to portray themselves as a highly agreeable person in one scene without altering their body shape, voice, or clothing. In this case, the dynamic elements of the animation, the motion and facial expressions, can be considered for expressing the personality. The style of motion is especially crucial for personality-based animation. The character can perform the same action following different patterns to signal different cues. For example, a walking animation can vary in speed, step length, hand-swing distance, and spine and neck curvature; these stylistic motion choices have perceptual psychological effects. While certain cultural elements can contribute to the meaning of such stylistic variation, the overall effect is usually universal.

The universality of personality in motion could be due to its physical nature. For example, introverts are often less energetic, and any motion that expresses low energy is slower and is attracted by gravity. In contrast, an energetic, and hence more extraverted, motion appears quicker and is performed with an upright posture. Studies often use a high-level understanding of motion to infer personality cues. To this end, Laban Movement Analysis (LMA)~\cite{groff1995laban} is a popular theory that examines human motion. LMA contains different categories that define motion; among them, LMA Efforts have strong relationships to personality~\cite{durupinar2016perform}.

LMA Efforts consist of \textit{Space}, \textit{Weight}, \textit{Time}, and \textit{Flow}. \textit{Space} describes the intention towards the environment surrounding the subject. It can be \textit{Direct} (single-focused) or \textit{Indirect} (multi-focused). \textit{Weight} describes the attitude towards gravity; in this sense, the action either opposes the gravitational force to show \textit{Light Weight}, or works with the force to represent \textit{Strong Weight}. \textit{Time} describes the continuous nature of the motion. It can be either \textit{Sustained}, such as in movements where time-based changes are not a dominant element, or \textit{Sudden}, with the urgency of the action being pronounced. There are other LMA parameters, such as \textit{Shape Qualities}, that describe the direction of body movement as \textit{Rising}, \textit{Sinking}, \textit{Spreading}, \textit{Enclosing}, \textit{Advancing}, or \textit{Retreating}. These six directions can be used to attract the hand gestures towards some point in space, which is effective for personality expression~\cite{sonlu2021conversational}. 

In addition to LMA-based parameterization of motion, studies also utilize measurements based on various joints, such as the distance between specific elements or the angle of certain joints~\cite{smith2017understanding}. It is worth noting that LMA does not provide a standard method for quantification; rather, it offers categories for the systematic classification of motion. To this end, studies use different quantifications based on verbal LMA descriptions~\cite{aristidou2015folk, durupinar2016perform, sonlu2021conversational}, which offer similar benefits. 

\subsubsection{Traditional Methods}
Traditional methods for personality expression often use expressive poses or facial expressions associated with specific personality traits~\cite{chin2013automatic}. A common workflow uses a perception study to assess perceived traits in captured stimuli, which are then analyzed for the common parameters influencing personality~\cite{koppensteiner2013motion}. With a set of candidate cues for the corresponding personality types, studies often combine these attributes to develop rule-based adjustments for each personality factor. Even in simple motion cues, such as the speed or acceleration of point-like objects, people can infer personality-related content~\cite{koppensteiner2011perceiving}. When combined in realistic agent motion, the cues' sum affects users' perception of personality. People often deduce personality from expressive motion cues with high accuracy~\cite{riggio1990display}. In the case of digital characters, this leads people to interpret the expressive cues similarly and reach a consensus about the agent's personality. Unlike actual people, digital characters do not possess ground-truth personality values and are hence only assigned to perceptual annotations.

Hand motion is essential for accurate personality expression, as it plays a dominant role in gesturing during communication~\cite{wang2016assessing}. The lack of information in short, simple motion sequences can cause users to perceive certain personality factors together~\cite{smith2017understanding}. For example, if the subject lacks clear cues of the intellectual aspect of their personality, the related factor of openness can be perceived alongside extraversion, resulting in a meta-factor known as plasticity. The remaining three factors are combined under the concept of stability, which encompasses an individual's emotional, social, and motivational stability. In addition to the magnitude of the facial expressions, the rendering style of the character is also important for accurate personality expression~\cite{hyde2016evaluating}. Cartoon characters can use more exaggerated poses and facial expressions than realistically rendered human characters, which affects the extent of expressive animation.

LMA-based movement modifications enable the transformation of personality expression in animation~\cite{durupinar2016perform}. However, not all personality factors are affected similarly by such movement adjustments. Body movements have the greatest influence on perceived extraversion; this factor is also the most commonly shared dimension across various personality theories. When combined with personality-based dialogue, speech, and facial expressions, agreeableness is also one of the factors that can be distinguished~\cite{sonlu2021conversational}. On the other hand, more intellectual factors, such as openness, are often difficult to perceive in short animated sequences and require more language-level interaction with the agent. Expressive virtual agents can utilize audiovisual sensors to track the user's current status and attitude. They can respond to the changes in the user's gaze and attention to support a natural conversation~\cite{saberi2021expressing}.

Individual low-level communication elements are often grouped utilizing a middle layer, such as LMA, to introduce a controlled variance. For example, \textit{Indirect Space} changes for adjusting a motion can include increasing the hand distance in the horizontal axis, rotating the feet to have a wider resting angle, and shifting the gaze of the agent among multiple targets~\cite{sonlu2021conversational}. Since such cues are typically small elements, they are not tested in isolation; the effect of the middle layer is evaluated by considering all the low-level elements that contribute to the same target. On the other hand, individual micro gestures also contribute to personality expression and can serve as a means to analyze stress~\cite{chen2023smg}. There are also high-level elements that contribute to personality. Rather than utilizing body motion or facial expression cues, such high-level features affect the overall behavior of the digital characters~\cite{su2007personality, shirvani2022personality}. For example, rather than how a character walks or speaks, the high-level control of personality-based behavior influences where the character walks and whom the character speaks to. An introverted agent may avoid speaking with other characters completely, while an extraverted one seeks social interaction. Such goal-based planning is more applicable to games and crowd simulations. Conversely, personality expression through audiovisual cues controlled by middle-level features can benefit all agent-driven applications.

\subsubsection{Data-driven Methods}
There is no complete solution to generate data-driven digital characters with personality expression. Instead, some systems can generate parts of an agent-based system with personality variation. For example, the dialogue text of a conversational character can be customized to express certain personality traits~\cite{mairesse2007personage}. LLM-based solutions can induce personality in free-form dialogue~\cite{jiang2023evaluating}. The agent's dialogue can be generated using automatic speech synthesis tailored to express different personality types~\cite{aylett2017speech}. Such systems utilize vocal features, such as pitch, intensity, and speaking rate, as well as certain speech features, including the length and frequency of pauses, as personality-related cues. The agent model's face can be generated to express certain personality traits~\cite{lang20193d}. Although using physical appearance to communicate different personalities is not possible for existing characters, such agents can still use cues in clothing or accessories~\cite{legde2019evaluating}. For example, an agent wearing formal clothes can signal high conscientiousness.

While there are many data-driven solutions for generative animation, personality-based variation in such applications remains limited, likely due to the scarcity of personality-annotated human motion datasets. Studies use similarity to example poses for motion matching to enable real-time character animation in human-agent interactions~\cite{vogt2014data}. However, such applications lack any personality-based variety. Automatic personality assessment can benefit similar studies by providing tailored variation for target personality types. Movement analysis helps personality estimation in data-driven systems~\cite{delgado2022automatic}. To this end, studies use specific angle measurements because joint combinations vary over time. Using multimodal features enhances the accuracy of personality estimation in crowds~\cite{cabrera2019multimodal}. Features such as proximity between subjects, gaze, and movement trajectories aid in classifying different personalities in crowd interaction scenarios. Gait features, such as the extent of hand and foot movement during walking, also reveal information about the subject's personality~\cite{wen2022reliability}.

In group interactions, head pose is an important feature for estimating personality~\cite{subramanian2013relationship}. Similarly, gaze behavior can signal personality and be classified based on certain patterns~\cite{ijuin2020exploring}. Facial appearance, body posture, and behavior are closely related to apparent personality and useful features in automatic personality assessment~\cite{junior2019first}. The growth of personality-annotated animation datasets can drive advances in the automatic synthesis of personality-based motion. Consequently, conversational systems can utilize fully automated agents to express the desired traits through multimodal architectures. Current applications manually combine various subsystems to support expressive personalities in embodied systems. For example, the agent's dialogue is generated separately from speech and animations. Multimodal datasets can enable the generation of the agent's complete behavior, potentially improving compatibility among the different elements of expressive digital characters.

\subsection{Motion Datasets}

Although there are data-driven approaches for extracting 3D joint locations from video samples~\cite{bazarevsky2020blazepose}, the lack of depth information in 2D video samples leads to poor motion quality. As a result, we focus on motion datasets that provide 3D joint rotations or positions. Among the datasets included, these 3D skeletal animations are either recorded using motion capture equipment or extracted using multiple calibrated cameras with additional depth information. Therefore, they are of higher quality than any motion extracted from single-camera videos.

There are certain datasets that only contain 2D data, but they are worth mentioning because they include personality annotations. For instance, the AMIGOS~\cite{correa2018amigos} dataset includes 40 participants who watched emotional video clips in single- or group-setting. Various physiological signal recordings, full-body videos, and participants' personality profiles are available. In this dataset, participants are not instructed to perform any actions and are mostly stationary throughout the samples. The SALSA~\cite{alameda2015salsa} dataset contains two video recordings of an indoor social event with 18 participants. The individuals' head and body positions and orientations are annotated, not their body poses. For each participant, self-reported personality questionnaire results are given. In this dataset, participants are not instructed to perform any special task, but appear to be moving around the given area. Multiple camera angles are available. Some dyadic actions (e.g., talking and pointing) are visible throughout the video but are difficult to automatically map to joint positions. We group the 3D motion datasets based on the number of subjects participating in the action.

\subsubsection{Single Person Action}
 Datasets focused on single-person motions are typically designed for action recognition research. These datasets often support various action types and styles, although they are mostly acted out. For example, the subjects are instructed to perform specific actions while in certain moods or emotions. Since these datasets exhibit good variance, they are suitable candidates for introducing personality annotations through perceptual studies.

The MoVi~\cite{ghorbani2021movi} dataset comprises 17 hours of video from four viewpoints, featuring 90 participants performing 21 actions, including walking, stretching, pointing, waving, and throwing. The annotations contain the 3D poses of the actions. The Berkeley MHAD~\cite{ofli2013berkeley} dataset contains 11 action categories performed by 12 participants. Depth video from multiple angles and motion capture of the 3D joint positions are available for each sample. This dataset includes action categories like jumping, waving, clapping, and throwing.

The UTD-MHAD~\cite{chen2015utd} dataset includes 27 actions performed by eight participants. A total of 861 video samples have 3D joint position annotations. Motion category examples include waving, clapping, pushing, walking, and catching.

\subsubsection{Dyadic Action}
Our target-sensitive motion generation system primarily focuses on dyadic actions; we rely on two-person interaction motions across different action categories. Since many overlaps occur during dyadic actions, the datasets in this category have lower accuracy than those for single-agent animations. Although some multi-agent interaction datasets include dyadic actions within their multiple-subject sequences, we focus only on datasets in which two subjects interact.

The ShakeFive2~\cite{van2016spatio} dataset comprises 153 videos of 8 different interaction categories, including fist bumping, handshaking, high-fiving, hugging, and explaining. The full-body skeletal annotation of the samples is also available. The SBU Kinect Interaction~\cite{yun2012two} dataset contains eight categories of dyadic interaction: Approaching, departing, pushing, kicking, punching, object exchange, hugging, and handshaking. Each category has at least 21 samples, and joint locations of the interactions are available.

The NTU RGB+D 120 dataset~\cite{liu2019ntu} comprises 114,480 video samples from 120 categories, of which 26 are dyadic. Some dyadic interactions include punching, kicking, pushing, pointing, hugging, and following. 3D body joints of the video clips are available. The AIR-Act2Act~\cite{ko2021air} dataset contains video and 3D joint positions of 10 action classes from three different views. There are 5,000 samples in total. Action categories include approaching, handshaking, high-fiving, calling, and threatening. The Talking With Hands 16.22 M dataset~\cite{lee2019talking} contains 50 hours of multimodal content from two-person, spontaneous conversations. 3D joint positions for the body and fingers are available. The videos also contain dialogue from conversations that can be associated with different emotional content.

The dataset by Aberman~et~al.~\cite{aberman2020unpaired} contains 605 motion capture animation segments in BVH format, performed in 16 styles, including old, depressed, childlike, and angry. The ZeroEGGS~\cite{ghorbani2022zeroeggs} dataset contains 67 sequences of performed monologues in 19 different motion styles. The total duration of the animations is 135 minutes. The animations are provided as BVH files that include finger motion. We manually segment ZeroEGGS animations into 3- to 7-second clips, yielding 1,291 animation samples for our study.

\section{Methodology}

To generate target-sensitive animation, we use a data-driven approach focused on individual poses. Specifically, we use the Transformer architecture to synthesize the main agent's current pose from the secondary agent's previous and current poses, the main agent's previous pose, and the target personality factors. The generated output pose for the main agent complements the secondary agent's current pose while expressing the target personality factors.

We use the Inter-X dataset~\cite{xu2024inter} to train our model with dyadic animations. The Inter-X dataset includes ground-truth personality annotations for the performing subjects. The annotations use the FFM personality dimensions and correspond to floating-point values within each factor's [0, 1] range. The dataset is captured using 89 unique subjects in different dyadic scenarios. The same subject can appear in multiple animations, either with different action categories or as a matching subject. For example, Subject A can have three variations of the handshake motion with Subject B, two with Subject C, and four with Subject B for the high-five motion. However, because the personality annotations are based on self-reported questionnaire responses, Subject A's personality will be the same across all samples, limiting personality variance in this dataset. Consequently, we include samples from Bandai~\cite{kobayashi2023motion} and ZeroEGGS~\cite{ghorbani2022zeroeggs} datasets to introduce more personality variance during training. However, the animation samples from these two datasets include single-agent actions and cannot be used directly in the dyadic animation synthesis pipeline; we use these samples only to learn the personality aspect of motion.

\begin{figure}
    \centering
    \includegraphics[width=\linewidth]{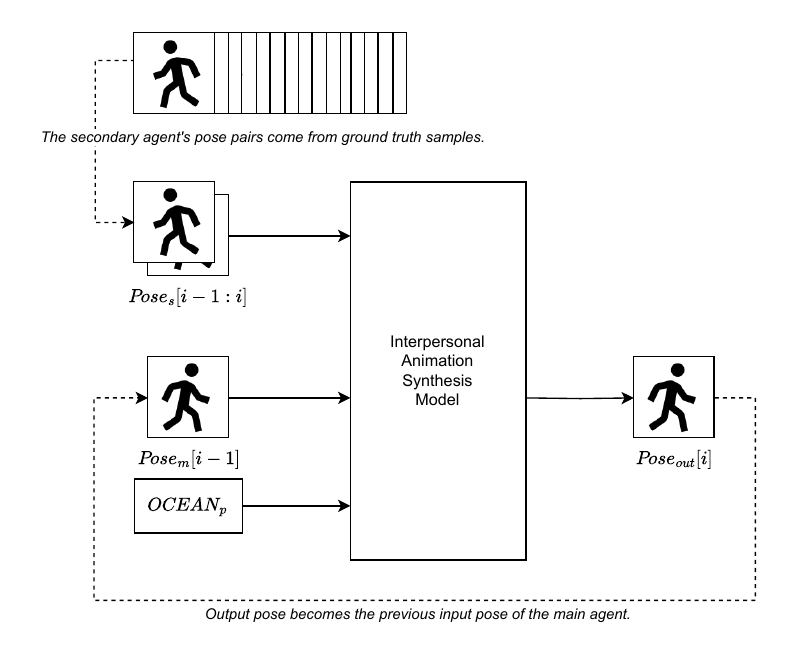}
    \caption[High-level summary of the interpersonal motion synthesis model.]{A high-level summary of our interpersonal motion synthesis model. The neural model inputs the current and previous poses for the secondary agent, the previous pose of the main agent, and the desired personality parameters to output the current pose for the main agent.}
    \Description[High-level summary of the interpersonal motion synthesis model.]{High-level summary of the interpersonal motion synthesis model.}
    \label{fig:model-summary}
\end{figure}

We summarize the system's high-level working logic in Figure~\ref{fig:model-summary}. The data-driven motion generation system operates on consecutive animation poses, taking as input the secondary and main agents' previous-frame poses and the secondary agent's current pose. The system also inputs the target personality using five orthogonal factors. The system's output is the main agent's current pose, expressing the desired personality traits while complementing the secondary agent's motion. We also require the output pose to be human-like and consistent across consecutive animation frames. Given that the secondary agent's motion does not include sudden jumps, feeding consecutive frames of its motion yields poses for the main agent that can be combined into a smooth animation. 

Note that we use the main agent's pose from the previous frame to generate the current frame's pose, helping produce a smooth animation that does not change drastically from one frame to the next. However, it also necessitates an initial pose for the main agent's motion. During inference, we use the ground-truth pose to generate the first current pose of the main agent. Then, each consecutive frame uses the previous frame's output pose to set the main agent's previous pose. The inputs regarding the secondary agent always use the ground-truth frames, ensuring a consistent stream drives the output. This way, even if certain outputs are less consistent, this inconsistency will not accumulate when generating subsequent frames of the same action, and the network can leverage the secondary agent's motion to synthesize consistent poses for the main agent. The secondary agent's poses drive the output, while the main agent's previous pose maintains continuity.

We use FFM personality factors to input the desired traits. Each factor is a floating-point number in the [0, 1] range, where zero corresponds to the low polarity of the factor, and one corresponds to the high polarity. All the samples we use in training, from the Inter-X, Bandai, and ZeroEGGS datasets, have personality annotations in the same format. However, since only the Inter-X dataset includes dyadic animations, we utilize the samples from the Bandai and ZeroEGGS datasets differently. During training, each batch of samples includes the network's ground truth input and output features (previous and current pose of the secondary agent and the previous pose of the main agent to be used as input, and the ground truth current pose of the main agent to be used to calculate loss), and additionally, a randomly selected pose pair from any of the three datasets to be used for the personality loss. We use motion features that influence personality perception to estimate personality features from the main agent's poses and a randomly selected pose pair. During training, we use the randomly selected sample's personality as input to the network and expect the model to generate an output that resembles the personality sample's pose in terms of its personality motion features.

Overall, dyadic samples are always paired and used as input to the network. However, the single-agent samples are used only for their personality values, and their corresponding poses are used to calculate the personality loss. Consequently, the network learns to produce poses that satisfy the target personality using previously learned motion features, without directly replicating those poses. This behavior helps maintain the semantic meaning of the motion, preventing different personality input values from dramatically changing the output. The personality input affects only certain stylistic choices within the range of motion variation.

\section{The Notation}

$\textit{Pose}_x$ is a vector of $21 \times 3$ that represents a pose of the agent using the global positions of 21 joints. We replace $x$ with $m$ for the main agent, $s$ for the secondary agent, and $p$ for the personality agent. For example, $\textit{Pose}_m$ represents one pose of the main agent corresponding to a single animation frame from the corresponding dataset we use in training. Since only the Inter-X samples contain dyadic motion, any motion pair $\{\textit{Pose}_m, \textit{Pose}_s\}$ is selected from Inter-X. We select $\textit{Pose}_p$ samples from all three datasets, as dyadic samples can also be used as two single-agent animations.

An animation sequence of $N$ frames contains $N$ individual poses. A specific pose that comes from a particular animation frame $i$ is shown as $\textit{Pose}_x[i]$, for $i \in \{0, 1, \ldots, N-1, N\}$. We use $\textit{Pose}_x[i]$ for the current pose and $\textit{Pose}_x[i-1]$ for the previous pose of the agent. Our current model considers both the current and previous poses during training and inference; however, the architecture can be expanded to support inputting the last $y$ frames, in which case $\textit{Pose}_x[i-y]$ can represent an earlier pose.

Each sample has a corresponding personality vector of size $5$, shown as $\textit{OCEAN}_x$. During training, the personality of the dyadic sample $\{\textit{Pose}_m, \textit{Pose}_s\}$, namely $\{\textit{OCEAN}_m, \textit{OCEAN}_s\}$, is not fed to the network directly. Instead, we input $\textit{OCEAN}_p$, the personality the network aims to express. $\textit{OCEAN}_x$ of a sample does not change based on the frame, so for a specific sample, $\textit{Pose}_x[i]$ and $\textit{Pose}_x[i-1]$ correspond to the same $\textit{OCEAN}_x$, and therefore we do not use a time index for the personality values.

We use motion features to model the personality and interpersonal constraints of animations. $\textit{Personality}_x[i]$ symbolizes the personality features of a sample for frame $i$, which contains a set of distances and angles based on the current configuration of the joint positions. For example, we aim for the network's output $\textit{Pose}_{out}[i]$ to be similar to $\textit{Pose}_p[i]$ in terms of its personality; $\textit{Personality}_{out}[i]$ should be similar to $\textit{Personality}_p[i]$ during training. The interpersonal constraints are a set of distance features, and they are computed over $\{\textit{Pose}_m[i], \textit{Pose}_s[i]\}$ and denoted by $\textit{Constraints}_{ms}[i]$. These constraints should be satisfied by the network's output so that the generated motion complements the secondary agent's motion. For example, the main agent's hand should be positioned at a specific distance from the secondary agent's hand so that the resulting animation appears as a handshake.

During training, each sample in a batch contains a paired $\{\textit{Pose}_m[i-1:i], \textit{Pose}_s[i-1:i]\}$ from Inter-X, that is, the two consecutive frames of both agents, and an unpaired $\textit{Pose}_p[i-1:i]$ to be used for learning the personality aspect. Each sample also contains a personality value $\textit{OCEAN}_x$. We feed $\textit{Pose}_m[i-1]$, $\textit{Pose}_s[i-1:i]$, and $\textit{OCEAN}_p$ to the network to receive $\textit{Pose}_{out}[i]$. The output $\textit{Pose}_{out}[i]$ should be similar to $\textit{Pose}_m[i]$ in terms of the interpersonal constraints and pose while expressing the traits of $\textit{OCEAN}_{p}$.

\section{The Losses}

We use a combination of losses (see Figure~\ref{fig:losses}) during training to support the aforementioned functionality in an end-to-end solution:

\begin{figure}
    \centering
    \includegraphics[width=\linewidth]{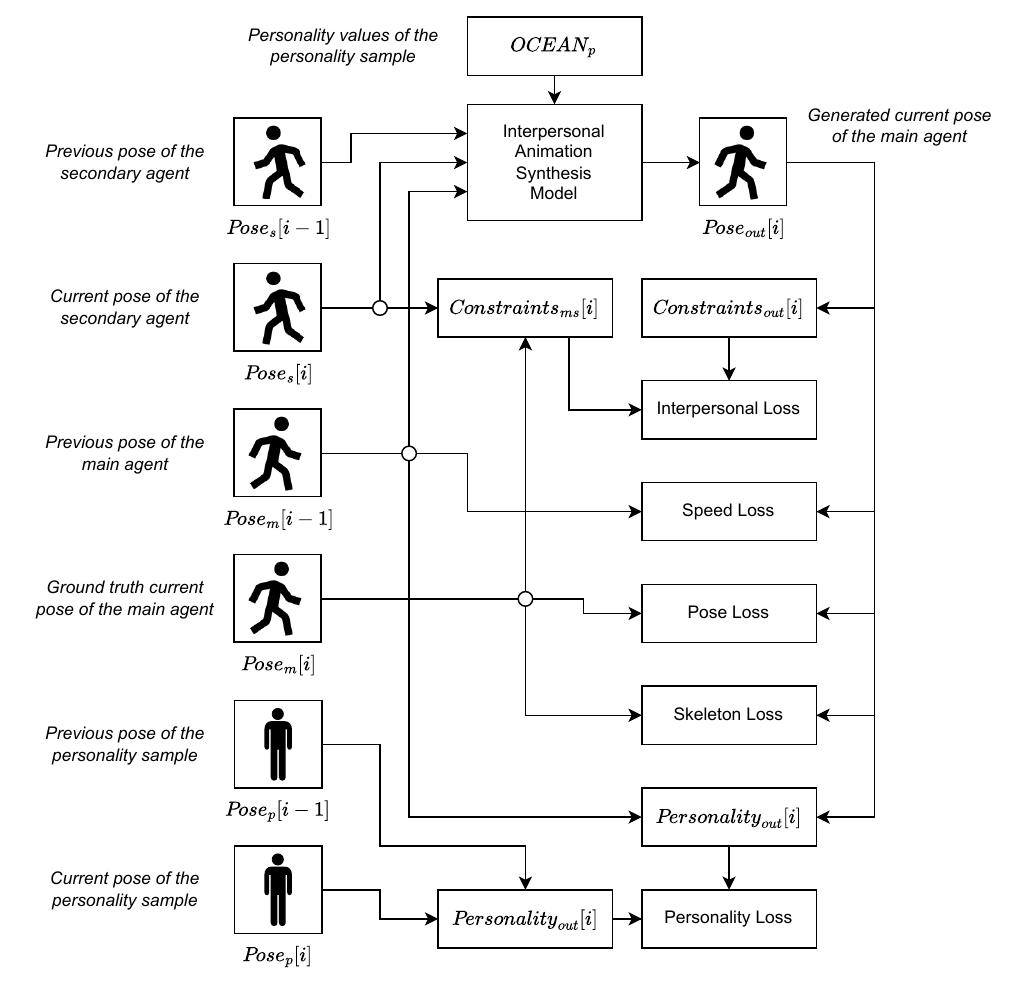}
    \caption[Data flow used in calculating the losses.]{The data flow used in calculating the different losses of the model during training. We show the conjunction points with small circles.}
    \Description[Data flow used in calculating the losses.]{The data flow used in calculating the different losses of the model during training.}
    \label{fig:losses}
\end{figure}

\begin{itemize}
    \item \textbf{Pose Loss ($\mathcal{L}_{\textit{pose}}$)}: This loss ensures the generated output for the main agent's current pose, $\textit{Pose}_{out}[i]$, is similar to the ground truth pose of the main agent for the current frame $\textit{Pose}_m[i]$, without considering any personality features. We use Mean Squared Error~(MSE) to formulate this loss between $\textit{Pose}_{out}[i]$ and $\textit{Pose}_m[i]$. Each distance in the feature vector is calculated individually, rather than using the Euclidean distance. Training the network solely on this loss is sufficient to generate the main agent's poses, but including personality requires additional losses.
    $$\mathcal{L}_{pose} = \frac{1}{N} \sum_{i=1}^{N}(\textit{Pose}_{out}[i]-\textit{Pose}_m[i])^2.$$
    
    \item \textbf{Personality Loss ($\mathcal{L}_{\textit{personality}}$)}: This loss ensures that the generated pose for the main agent, $\textit{Pose}_{out}[i]$, shows person\-ality-related motion features $\textit{Personality}_{out}[i]$, that are similar to $\textit{Personality}_p[i]$. We calculate $\textit{Personality}_{out}[i]$ over the generated pose $\textit{Pose}_{out}[i]$ using the distances and angles that are shown to be influential on perceived personality. Similarly, $\textit{Personality}_p[i]$ is calculated over $\textit{Pose}_p[i]$. $\textit{Personality}_x[i]$ includes parameters such as the Euclidean distance between the hands, the Euclidean distance between the right hand and the head, and the positive angle defined by the corner following the joints of the hips-spine-neck. $\mathcal{L}_{\textit{pose}}$ and $\mathcal{L}_{\textit{personality}}$ may conflict; the optimization process balances the losses to produce an output that satisfies both conditions. However, this requires additional losses to ensure the human-likeness of the generated poses.
    $$\mathcal{L}_{personality} = \frac{1}{N} \sum_{i=1}^{N}(\textit{Personality}_p[i]-\textit{Personality}_{out}[i])^2.$$
    
    \item \textbf{Skeleton Loss ($\mathcal{L}_{\textit{skeleton}}$)}: We use global positions of the joints as $\textit{Pose}_x$ features to simplify calculations during training. Most of our losses depend on the distances between joints, and conversions between different joint representations (position and rotation) can introduce a bottleneck in the system's performance. Furthermore, using joint positions enables the network to automatically account for differences in body shape. For example, suppose the output pose should reach a certain target position. In that case, this is achieved directly using distance-based losses, and the network outputs the hand's location to satisfy all conditions. On the other hand, the generated positions for the main agent's joints may cause limb-length discrepancies due to various losses, leading to unnatural motion. $\mathcal{L}_{\textit{skeleton}}$ assures that the generated pose $\textit{Pose}_{out}[i]$ has limb lengths that are the same as $\textit{Pose}_m[i-1]$. In other words, each limb's length (the Euclidean distance between the linked joints) must be the same in the previous (ground truth) and current (generated) poses for the main agent. We calculate $\textit{Skeleton}_x$, which is a vector of size 21 that contains the Euclidean distance between each linked joint based on the SMPL body definition, over $\textit{Pose}_m[i-1]$ and $\textit{Pose}_{out}[i]$. $\mathcal{L}_{\textit{skeleton}}$ is formed as the MSE between $\textit{Skeleton}_m$ and $\textit{Skeleton}_{out}$. Since the body configuration is time-invariant, we do not use time indices on the limb-length vectors.
    $$\mathcal{L}_{skeleton} = \frac{1}{N} \sum_{i=1}^{N}(\textit{Skeleton}_m-\textit{Skeleton}_{out})^2.$$

    \item \textbf{Speed Loss ($\mathcal{L}_{\textit{speed}}$)}: The animation samples we utilize in training contain a pose at each frame, and since the motion capture devices use a constant frame rate, the resulting consecutive poses do not change dramatically. There is a maximum speed at which each joint can travel between two consecutive frames. $\mathcal{L}_{\textit{speed}}$ ensures that the generated current pose of the main agent, $\textit{Pose}_{out}[i]$, is not too different from the main agent's previous pose, $\textit{Pose}_m[i-1]$. We use the MSE between $\textit{Pose}_{out}[i]$ and $\textit{Pose}_m[i-1]$ to calculate the Speed Loss; this loss approaches the average joint speed of the samples during training.
    $$\mathcal{L}_{speed} = \frac{1}{N} \sum_{i=1}^{N}(\textit{Pose}_{out}[i]-\textit{Pose}_m[i-1])^2.$$
    
    \item \textbf{Interpersonal Loss ($\mathcal{L}_{\textit{interpersonal}}$)}: Interpersonal dyadic actions follow specific rules that determine the motion of certain joints. Not all joints contribute to dyadic actions in the same way; the legs, for example, can be positioned freely during a handshake, but the hands have an essential role in such motions. Although $\mathcal{L}_{\textit{pose}}$ directs the network to learn the output poses that complement the secondary agent's motion, $\mathcal{L}_{\textit{interpersonal}}$ adds additional importance to the joints forming interpersonal action. We calculate $\textit{Constraints}_{ms}[i]$, the ground truth interpersonal constraints using the pair $\{\textit{Pose}_m[i], \textit{Pose}_s[i]\}$, and $\textit{Constraints}_{out}[i]$, the interpersonal constraint features of the current output, using the pair $\{\textit{Pose}_{out}[i], \textit{Pose}_s[i]\}$. Both calculations use the secondary agent's current pose and either the ground truth or the generated output for the main agent's current pose. $\textit{Constraints}_{x}[i]$ is a vector of features. The interpersonal constraint features include distances between the two agents' joints, such as the distance between one agent's left hand and the other agent's left hand, or between one agent's head and the other agent's right-hand joints. These features are constructed from possible pairs among the hand, elbow, foot, knee, head, and hip joints, such that each pair uses one joint from either the main or the secondary agent.
    $$\mathcal{L}_{interpersonal} = \frac{1}{N} \sum_{i=1}^{N}(\textit{Constraints}_{ms}[i]-\textit{Constraints}_{x}[i])^2.$$
\end{itemize}

The total loss $\mathcal{L}_{\textit{total}}$ is calculated as the average of the sum of all loss elements: \\
\centerline{$\mathcal{L}_{\textit{total}} = \frac{1}{5}(\mathcal{L}_{\textit{pose}} + \mathcal{L}_{\textit{personality}} + \mathcal{L}_{\textit{skeleton}} + \mathcal{L}_{\textit{speed}} + \mathcal{L}_{\textit{interpersonal}})$.}

\section{The Architecture}

Our interpersonal animation synthesis network uses transformer encoders as building blocks. The network inputs the previous pose of the main agent $\textit{Pose}_m[i-1]$, the previous and current poses of the secondary agent $\textit{Pose}_s[i-1:i]$, and the target personality traits $\textit{OCEAN}_p$ to synthesize the main agent's current pose expressing the desired traits $\textit{Pose}_{out}[i]$. The input is fed to four sequential layers of transformer encoder units.

We utilize \textit{TransformerEncoderLayer} of PyTorch, which is an implementation based on \textit{Attention is All You Need}~\cite{vaswani2017attention}. We used the default values for the feedforward network model ($2,048$), the dropout rate ($0.1$), and the ReLU (Rectified Linear Unit) activation function. The final fully connected layer reduced the output size to the number of output features (22 joints $\times$ 3 dimensions). We use the Rectified Adam optimizer~\cite{liu2019variance} with its default values. We track the cumulative loss and save the network with the lowest loss. We train on an RTX 4060 GPU for 500 epochs with a batch size of 32.

\section{Evaluation}

The evaluation of the generative system involves generating stimuli, conducting the online study, and reporting the results. We discuss the outcomes for each personality factor in relation to the system's performance.

\subsection{The Stimuli}

\begin{figure}[htbp]
    \centering
    \includegraphics[width=\linewidth]{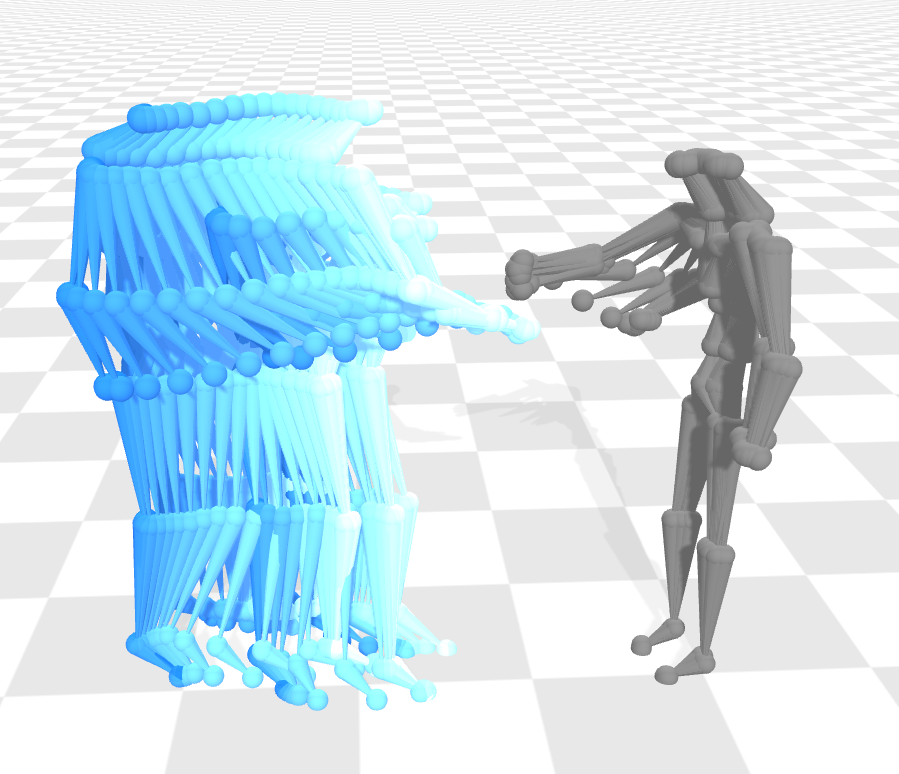}
    \caption[Sample generated animation.]{A sample generated animation rendered using stick figures. The gray figures depict the secondary agent's movements, and the blue figures show the generated main agent's motion. We overlay the agent poses across multiple frames to depict the movement; the main agent's color shifts to white in later frames.}
    \Description[Sample generated animation.]{A sample generated animation rendered using stick figures.}
    \label{fig:stimuli-sample}
\end{figure}

We evaluate our system based on its ability to distinguish between opposing factors. To this end, we selected two handshakes and two high-fives animations from the Inter-X dataset, with the main agent's ground-truth personality labels being close to neutral. In other words, the sample with the smallest average distance to a hypothetical average personality where all factors are 0, assuming the personality factor values are normalized to the range $[-1, 1]$. Since the dataset contains multiple takes of the same subjects interacting, we select the take with fewer distracting elements, such as additional movements that are not integral to the main action. We use our generative model to synthesize altered versions of each motion using different target personalities, low and high. An example output showing high extraversion is shown in Figure~\ref{fig:stimuli-sample}, where the body's reach is extended.

For each original sample, $HS_1$ and $HS_2$ for handshaking and $HF_1$ and $HF_2$ for high-five animations, we generate an altered version such as $X^y_{HS_1}$, where $X$ refers to the selected factor to alter as one of $\{O, C, E, A, N\}$, and $y$ refers to the direction of change as one of $\{+, -\}$. For example, $E^+_{HS_1}$ denotes the generated animation using the secondary agent's motion from the $HS_1$ sample, with a focus on expressing high extraversion. Consequently, we expect the perceived extraversion of this sample to be high. In contrast, the perceived extraversion of the generated $E^-_{HS_1}$ is expected to be low. Our user study compares the low and high versions of the same animation, focusing on individual traits in turn.

We compare the opposing-polarity versions of each task's animation using a single factor. For example, the success in distinguishing extraversion for the sample $HS_1$ is based on the users' preference of $E^+_{HS_1}$ over $E^-_{HS_1}$ for the high trait perception. Similarly, we expect the user to choose $E^-_{HS_1}$ over $E^+_{HS_1}$ for the question measuring low trait perception.

\subsection{The User Study}

Our survey questions use the Ten Item Personality Inventory (TIPI) \cite{gosling2003ten}, which measures specific FFM factors with either direct or inverse relations. Users click on the buttons to indicate their answer as either \textit{Left}, \textit{Equal}, or \textit{Right} to the questions shown in Table~\ref{tab:evaluation-questions}. We randomize the left-right arrangement of the samples within each task to avoid placement bias.

\begin{table}[htbp]
\setlength{\tabcolsep}{3.2pt}
\footnotesize
\begin{tabular}{|c|c|c|l|}
\hline
\textbf{No} & \textbf{Factor} & \textbf{Polarity} & \textbf{Question} \\ \hline
1 & E & $+$ & Which is more extraverted, enthusiastic? \\ \hline
2 & A & $-$ & Which is more critical, quarrelsome? \\ \hline
3 & C & $+$ & Which is more dependable, self-disciplined? \\ \hline
4 & N & $+$ & Which is more anxious, easily upset? \\ \hline
5 & O & $+$ & Which is more open to new experiences, complex? \\ \hline 
6 & E & $-$ & Which is more reserved, quiet? \\ \hline
7 & A & $+$ & Which is more sympathetic, warm? \\ \hline
8 & C & $-$ & Which is more disorganized, careless? \\ \hline
9 & N & $-$ & Which is calmer, emotionally stable? \\ \hline 
10 & O & $-$ & Which is more conventional, uncreative? \\ \hline
\end{tabular}
\caption[User study questions for evaluation.]{The questions asked in the user study to evaluate each generated pair. The participants answer each question as one of \textit{Left}, \textit{Equal}, or \textit{Right}.}
\label{tab:evaluation-questions}
\end{table}

\begin{figure}[htbp]
    \centering
    \includegraphics[width=\linewidth]{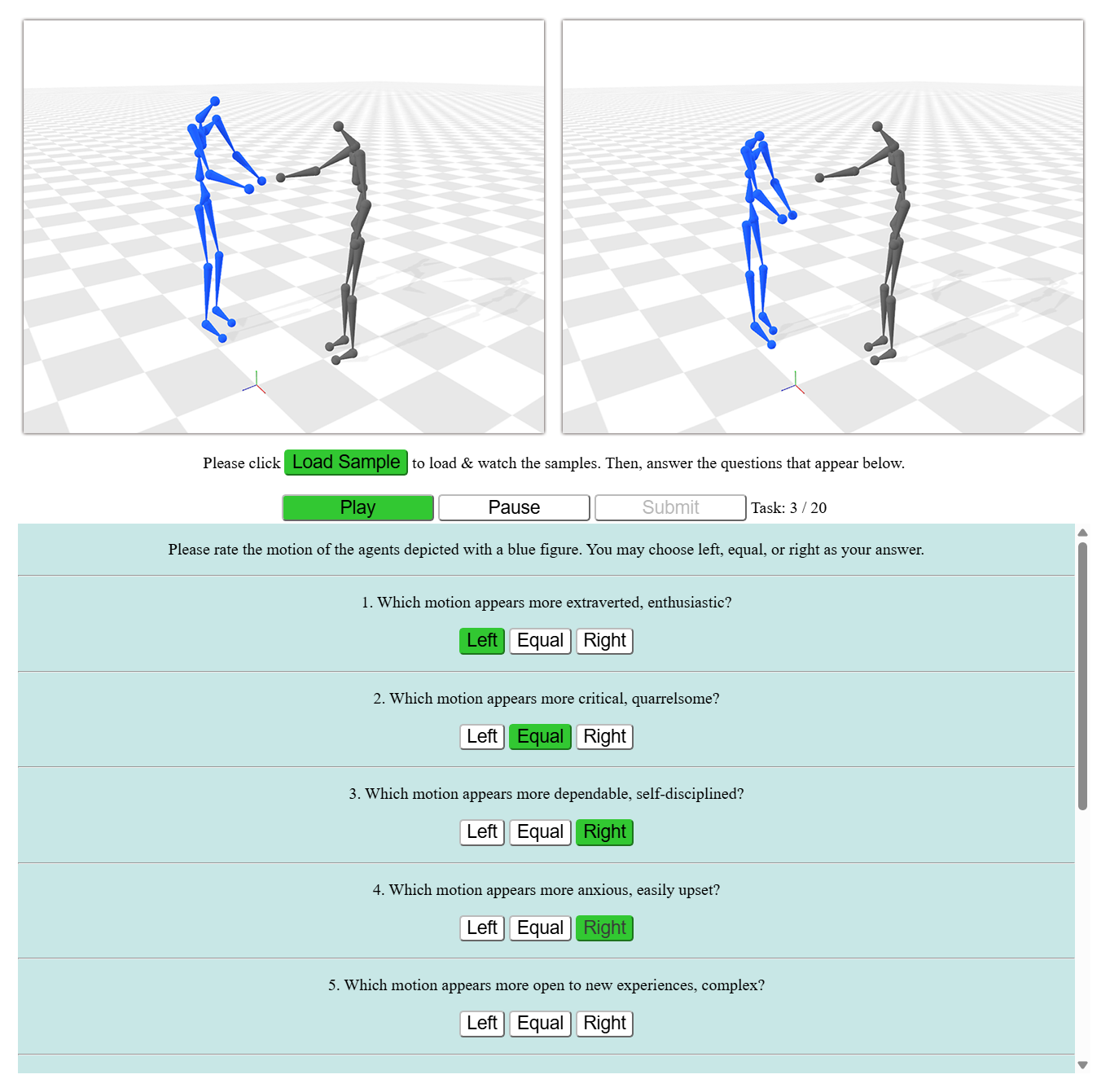}
    \caption[Example screenshot from the user study.]{An example screenshot from the user study. The samples are displayed side by side in a loop. The participant can pause and resume the generated animations using the buttons. Each question should be answered before submitting the task; the submit button is enabled once the user chooses an answer for each question.}
    \Description[Example screenshot from the user study.]{Example screenshot from the user study.}
    \label{fig:evaluation-screenshot}
\end{figure}

The participants view the two animations side by side. The animations loop unless the user clicks on the pause button. Users can play the generated samples individually or in sync. The animations are rendered using stick figures to minimize bias due to variations in body shape. The participants view the agents from a fixed angle. We did not give the user any camera controls so that each participant could view the scene from the same angle. Otherwise, a difference in users' preferred viewing angles could lead to different perceptions~\cite{jones2012signals}. Participants were required to answer each question to complete the task. They were free to take a break and resume the experiment at their convenience. Participants were allowed to change their answers for the current task, which was fixed after submission, with no return to a previously submitted task. Figure~\ref{fig:evaluation-screenshot} shows an example view of the participants.

We perform a user study~\footnote{Bilkent University Ethical Committee for Human Research approved the user study with the decision number \.{I}AEK\_2024\_07\_16\_02.} to evaluate the results. We included 20 tasks (four ground truth samples transformed with five target factors, high and low) for each participant. We recruited participants via the online crowdsourcing platform Prolific. Upon completing all tasks, participants were paid based on their average time spent in the study. Thirty individuals (16 male, 11 female, three not specified) participated in our evaluation study with a mean age of $34.16\pm12.73$. Each participant spent an average of $18.13\pm4.26$ minutes on the 20 tasks completed using our online survey page. We randomized the order in which the sample pairs appeared to prevent bias. The participants were from various countries: 12 from South Africa, 9 from Europe, 5 from the United States, and the remainder from other continents.

\subsection{Results}

For each generated sample pair, we collect data on the perceived personality of all factors. We expect the largest differences in the target factor where the network alters; however, it is common for personality factors to be perceived in relation to one another~\cite{smith2017understanding}. This behavior is especially true when there are limited cues on certain factors. The TIPI questionnaire includes two questions for each personality factor, with one reverse-scored. To analyze the results, we replace the user's left/right choices with high/low based on the sample placement. For example, the expected answer for a question measuring positive extraversion is the high sample (which can be located on the right or left, depending on the random placement). Similarly, we expect the low version to be selected for a reverse-scored question. We map user choices to $1$ if they select the expected answer, $0$ if they select the equal option, and $-1$ if they select the opposite option. Then we summarize the questions that focus on the same factor.

For instance, if the participant chose a ``high'' sample for the question asking ``Which is more extraverted, enthusiastic?'', we obtain a score of 1 for extraversion. If, for the reverse-scored question on extraversion, asking ``Which is more reserved, quiet?'', they choose the ``low'' sample, then we obtain another score of 1 for extraversion, bringing the total to 2. Consequently, for each personality factor, we obtain a value in the range $[-2, 2]$ that indicates the user's confidence in the system's performance. The score of $2$ indicates that the system successfully distinguishes the target factor in the correct direction. The score of $-2$ indicates that the system creates a difference in the opposite direction, which can still be useful if we reverse the signs. On the other hand, a score near $0$ indicates that the system cannot create a discernible difference. For convenience, we normalize these measurements to the range of $[-1, 1]$.

To assess the significance of the difference between the paired samples, we compare participants' answers to the questions using a uniform random order. For example, the task that compares $E^+_{HS_1}$ and $E^-_{HS_1}$ is called $E_{HS_1}$; this is the first handshaking animation, modified to reflect high- and low-extraversion expressions. Based on 30 participants, the expected uniform random answers for each personality question in this task would be 10 \textit{Left}, 10 \textit{Equal}, and 10 \textit{Right}. We use the T-test to compare the actual distribution with uniform randomness, and the resulting value indicates the significance of the difference. If the obtained p-value is close to zero, the mean of the distribution is significantly different than the random distribution.

We report the T-test results for each task and each question measuring the polarity of a personality factor in Table~\ref{tab:ttest-1}. In this table, we also report the combined overall results for the tasks that focus on altering the same personality factor. For example, $E_{Comb.}$ gathers all four tasks that focus on altering extraversion ($E_{HS_1}$, $E_{HS_2}$, $E_{HF_1}$, and $E_{HF_2}$) together. In this case, the distribution is compared to uniform randomness with 120 participants; as the number of responses increases, a more significant result is more likely. Consequently, we ignore the significant combined results if none of the individual tasks are significant. For example, the question focusing on $O+$ has a significant effect on $E_{Comb.}$, but the individual results have no significant effect; we conclude that differences in extraversion have no significant effect on openness perception.

\begin{table}[htbp]
    \centering
    \setlength{\tabcolsep}{3.8pt}
    \scriptsize
    \begin{tabular}{|c|cc|cc|cc|cc|cc|}
    \hline
    \textbf{Set} & $O+$ & $O-$ & $C+$ & $C-$ & $E+$ & $E-$ & $A+$ & $A-$ & $N+$ & $N-$ \\ \hline
    $O_{HS_1}$ & $.878$ & $.499$ & $.744$ & $.865$ & $.512$ & $.628$ & $.321$ & $.744$ & $.390$ & $.869$ \\ \hline
    $O_{HS_2}$ & $.371$ & $.744$ & $.872$ & $.720$ & $.252$ & $.194$ & $.523$ & $.001$ & $.628$ & $.872$ \\ \hline
    $O_{HF_1}$ & $.252$ & $.307$ & $.348$ & $.277$ & $.081$ & $.307$ & $.265$ & $.335$ & $.158$ & $.206$ \\ \hline
    $O_{HF_2}$ & $.869$ & $.628$ & $.277$ & $.872$ & $.544$ & $.646$ & $.646$ & $.875$ & $.348$ & $.646$ \\ \hline
    \hline
    $O_{Comb.}$ & $.937$ & $.450$ & $.422$ & $.355$ & \cellcolor[HTML]{cccccc}{$.036$} & $.101$ & $.106$ & $.685$ & $.060$ & $.468$ \\ \hline
    \hline
    $C_{HS_1}$ & $.001$ & $.628$ & $.289$ & $.762$ & \cellcolor[HTML]{cccccc}{$.041$} & $.158$ & $.429$ & $.224$ & $.597$ & $.729$ \\ \hline
    $C_{HS_2}$ & $.628$ & $.875$ & $.762$ & $.277$ & $.110$ & $.637$ & $.744$ & $.628$ & $.110$ & $.534$ \\ \hline
    $C_{HF_1}$ & $.750$ & $.875$ & $.452$ & $.206$ & \cellcolor[HTML]{cccccc}{$.005$} & $.065$ & $.110$ & $.100$ & $.534$ & $.637$ \\ \hline
    $C_{HF_2}$ & $.646$ & $.534$ & $.429$ & $.441$ & $.348$ & $.646$ & $.073$ & $.881$ & $.441$ & $.238$ \\ \hline
    \hline
    $C_{Comb.}$ & $.747$ & $.689$ & $.141$ & $.159$ & \cellcolor[HTML]{cccccc}{$.001$} & $.111$ & \cellcolor[HTML]{cccccc}{$.023$} & $.571$ & $.194$ & $.322$ \\ \hline
    \hline
    $E_{HS_1}$ & $.206$ & $.441$ & $.300$ & $.088$ & \cellcolor[HTML]{cccccc}{$.001$} & \cellcolor[HTML]{cccccc}{$.002$} & $.653$ & $.218$ & $.096$ & $.544$ \\ \hline
    $E_{HS_2}$ & $.136$ & $.757$ & $.553$ & $.884$ & \cellcolor[HTML]{cccccc}{$.001$} & \cellcolor[HTML]{cccccc}{$.001$} & $.452$ & $.452$ & \cellcolor[HTML]{cccccc}{$.046$} & $.081$ \\ \hline
    $E_{HF_1}$ & $.088$ & $.462$ & $.646$ & $.881$ & \cellcolor[HTML]{cccccc}{$.001$} & \cellcolor[HTML]{cccccc}{$.001$} & $.277$ & $.768$ & $.206$ & $.348$ \\ \hline
    $E_{HF_2}$ & $.878$ & $.744$ & $.147$ & $.125$ & $.051$ & \cellcolor[HTML]{cccccc}{$.019$} & $.472$ & $.096$ & \cellcolor[HTML]{cccccc}{$.033$} & $.125$ \\ \hline
    \hline
    $E_{Comb.}$ & \cellcolor[HTML]{cccccc}{$.032$} & $.434$ & $.075$ & $.120$ & \cellcolor[HTML]{cccccc}{$.001$} & \cellcolor[HTML]{cccccc}{$.001$} & $.129$ & \cellcolor[HTML]{cccccc}{$.047$} & \cellcolor[HTML]{cccccc}{$.001$} & \cellcolor[HTML]{cccccc}{$.016$} \\ \hline
    \hline
    $A_{HS_1}$ & $.071$ & $.441$ & $.300$ & $.088$ & $.179$ & $.065$ & \cellcolor[HTML]{cccccc}{$.005$} & $.129$ & $.307$ & $.544$ \\ \hline
    $A_{HS_2}$ & $.194$ & $.224$ & $.584$ & $.597$ & $.300$ & $.250$ & \cellcolor[HTML]{cccccc}{$.002$} & \cellcolor[HTML]{cccccc}{$.004$} & $.065$ & $.277$ \\ \hline
    $A_{HF_1}$ & $.597$ & $.241$ & $.512$ & $.646$ & $.762$ & $.872$ & $.194$ & $.762$ & $.637$ & $.348$ \\ \hline
    $A_{HF_2}$ & $.429$ & $.750$ & $.100$ & $.523$ & \cellcolor[HTML]{cccccc}{$.024$} & $.206$ & \cellcolor[HTML]{cccccc}{$.002$} & \cellcolor[HTML]{cccccc}{$.032$} & $.158$ & $.194$ \\ \hline
    \hline
    $A_{Comb.}$ & $.075$ & $.497$ & $.138$ & $.088$ & \cellcolor[HTML]{cccccc}{$.014$} & \cellcolor[HTML]{cccccc}{$.026$} & \cellcolor[HTML]{cccccc}{$.001$} & \cellcolor[HTML]{cccccc}{$.001$} & $.055$ & $.307$ \\ \hline
    \hline
    $N_{HS_1}$ & $.417$ & $.869$ & $.265$ & $.750$ & $.081$ & $.252$ & $.869$ & $.523$ & $.158$ & $.348$ \\ \hline
    $N_{HS_2}$ & $.860$ & $.720$ & $.390$ & $.404$ & \cellcolor[HTML]{cccccc}{$.021$} & $.534$ & $.737$ & $.860$ & $.512$ & $.417$ \\ \hline
    $N_{HF_1}$ & $.001$ & $.512$ & $.744$ & \cellcolor[HTML]{cccccc}{$.045$} & $.073$ & $.136$ & $.872$ & $.417$ & $.091$ & $.757$ \\ \hline
    $N_{HF_2}$ & $.486$ & $.628$ & $.206$ & $.878$ & $.158$ & $.534$ & $.206$ & $.182$ & $.147$ & $.348$ \\ \hline
    \hline
    $N_{Comb.}$ & $.001$ & $.396$ & $.138$ & $.104$ & \cellcolor[HTML]{cccccc}{$.001$} & $.052$ & $.322$ & $.403$ & \cellcolor[HTML]{cccccc}{$.008$} & $.129$ \\
    \hline
    \end{tabular}
    \caption[Pairwise comparisons of the results.]{The pairwise comparisons focus on altering each personality factor. The columns indicate the questions that measure the polarity of each personality factor. Rows indicate either a specific altered motion pair or the combined version of all such pairs, both of which focus on altering the same factor. We report the p-values from two-tailed T-tests against the null hypothesis of uniform randomness. The statistically significant results where $p > 0.05$ are highlighted.}
    \label{tab:ttest-1}
\end{table}

We observe a strong effect on personality perception when the network focuses on altering extraversion and agreeableness. Openness differences have no significant effect, and conscientiousness differences have a weak influence on perceptions of extraversion. Differences in extraversion in the output have a significant effect on perceptions of extraversion and a minor effect on perceptions of neuroticism. Changes in agreeableness mainly influence perceptions of agreeableness, though they also slightly affect perceptions of extraversion. Neuroticism's effect is very limited in perception; samples that differ in neuroticism are perceived differently along the extraversion factor.

Table~\ref{tab:ttest-2} shows the results when we combine the questions that measure a particular factor using the standard TIPI evaluation. The reverse-scored factor answers are taken with the opposite sign in this case. For example, if the user chose the ``high'' sample for $E+$, represented with $+1$, and the ``low'' sample for $E-$, represented with $-1$, then we calculate the overall $E$ score as $+1 - (-1) = 2$. We normalize the sum back to the $[-1, 1]$ range to report the values alongside the T-test results, rather than using uniform randomness or the distribution's mean. We expect the mean score of the personality measurements to be close to 1 for the factor that the network aims to alter in a successful system. For example, if the system's changes regarding extraversion create an observable difference, the extraversion mean for this group of samples should be close to 1. We also observe that changes in the network regarding a particular factor affect perceptions of other factors. In particular cases, this effect may work in the opposite direction. For example, we observe that differences in extraversion within the network have an inverse effect on perceptions of agreeableness. Highly extraverted samples are perceived as low in agreeableness.

\begin{table}
    \centering
    \scriptsize
    \setlength{\tabcolsep}{3.6pt}
    \begin{tabular}{|c|rr|rr|rr|rr|rr|}
    \hline
    \textbf{Set} & \multicolumn{1}{c}{$\rho_O$} & \multicolumn{1}{c|}{$\mu_O$} & \multicolumn{1}{c}{$\rho_C$} & \multicolumn{1}{c|}{$\mu_C$} & \multicolumn{1}{c}{$\rho_E$} & \multicolumn{1}{c|}{$\mu_E$} & \multicolumn{1}{c}{$\rho_A$} & \multicolumn{1}{c|}{$\mu_A$} & \multicolumn{1}{c}{$\rho_N$} & \multicolumn{1}{c|}{$\mu_N$} \\ \hline
    $O_{HS_1}$ & $.635$ & $.083$ & $.927$ & $-.017$ & $.509$ & $.117$ & $.720$ & $.067$ & $.706$ & $.067$ \\ \hline
    $O_{HS_2}$ & $.723$ & $-.067$ & $.922$ & $.017$ & $.168$ & $.250$ & $.716$ & $.067$ & $.854$ & $.033$ \\ \hline
    $O_{HF_1}$ & $.218$ & $.217$ & $.255$ & $.217$ & $.112$ & $.283$ & $.247$ & $.217$ & $.138$ & $.283$ \\ \hline
    $O_{HF_2}$ & $.716$ & $-.067$ & $.468$ & $.133$ & $.556$ & $.117$ & $.729$ & $.067$ & $.407$ & $.150$ \\ \hline
    \hline
    $O_{Comb.}$ & $.646$ & $.042$ & $.332$ & $.087$ & \cellcolor[HTML]{cccccc}{$.034$} & \cellcolor[HTML]{cccccc}{$.192$} & $.247$ & $.104$ & $.123$ & $.133$ \\ \hline
    \hline
    $C_{HS_1}$ & $.782$ & $-.050$ & $.653$ & $.083$ & \cellcolor[HTML]{cccccc}{$.045$} & \cellcolor[HTML]{cccccc}{$.367$} & $.850$ & $-.033$ & $.622$ & $-.083$ \\ \hline
    $C_{HS_2}$ & $.711$ & $.067$ & $.431$ & $.150$ & $.227$ & $.217$ & $.653$ & $.083$ & $.197$ & $.233$ \\ \hline
    $C_{HF_1}$ & $.931$ & $-.017$ & $.262$ & $.217$ & \cellcolor[HTML]{cccccc}{$.009$} & \cellcolor[HTML]{cccccc}{$.450$} & $.064$ & $.333$ & $.531$ & $.117$ \\ \hline
    $C_{HF_2}$ & $.928$ & $-.017$ & $.390$ & $.167$ & $.780$ & $.050$ & $.241$ & $.200$ & $.259$ & $.200$ \\ \hline
    \hline
    $C_{Comb.}$ & $.963$ & $-.004$ & $.099$ & $.154$ & \cellcolor[HTML]{cccccc}{$.003$} & \cellcolor[HTML]{cccccc}{$.271$} & $.097$ & $.146$ & $.190$ & $.117$ \\ \hline
    \hline
    $E_{HS_1}$ & $.258$ & $.217$ & $.108$ & $.300$ & \cellcolor[HTML]{cccccc}{$.001$} & \cellcolor[HTML]{cccccc}{$.700$} & $.337$ & $-.183$ & $.179$ & $.250$ \\ \hline
    $E_{HS_2}$ & $.313$ & $.183$ & $.800$ & $.050$ & \cellcolor[HTML]{cccccc}{$.001$} & \cellcolor[HTML]{cccccc}{$.783$} & $.386$ & $-.167$ & \cellcolor[HTML]{cccccc}{$.042$} & \cellcolor[HTML]{cccccc}{$.400$} \\ \hline
    $E_{HF_1}$ & $.145$ & $.267$ & $.731$ & $.067$ & \cellcolor[HTML]{cccccc}{$.001$} & \cellcolor[HTML]{cccccc}{$.750$} & $.445$ & $-.150$ & $.201$ & $.233$ \\ \hline
    $E_{HF_2}$ & $.784$ & $-.050$ & $.090$ & $.300$ & \cellcolor[HTML]{cccccc}{$.013$} & \cellcolor[HTML]{cccccc}{$.450$} & $.169$ & $-.267$ & \cellcolor[HTML]{cccccc}{$.044$} & \cellcolor[HTML]{cccccc}{$.350$} \\ \hline
    \hline
    $E_{Comb.}$ & $.103$ & $.154$ & $.054$ & $.179$ & \cellcolor[HTML]{cccccc}{$.001$} & \cellcolor[HTML]{cccccc}{$.671$} & \cellcolor[HTML]{cccccc}{$.039$} & \cellcolor[HTML]{cccccc}{$-.192$} & \cellcolor[HTML]{cccccc}{$.001$} & \cellcolor[HTML]{cccccc}{$.308$} \\ \hline
    \hline
    $A_{HS_1}$ & $.141$ & $.283$ & $.087$ & $.300$ & $.069$ & $-.333$ & \cellcolor[HTML]{cccccc}{$.020$} & \cellcolor[HTML]{cccccc}{$.450$} & $.378$ & $-.167$ \\ \hline
    $A_{HS_2}$ & $.168$ & $.250$ & $.001$ & $.000$ & $.207$ & $-.250$ & \cellcolor[HTML]{cccccc}{$.001$} & \cellcolor[HTML]{cccccc}{$.583$} & $.100$ & $-.317$ \\ \hline
    $A_{HF_1}$ & $.376$ & $-.150$ & $.544$ & $.117$ & $.786$ & $-.050$ & $.354$ & $.167$ & $.390$ & $.150$ \\ \hline
    $A_{HF_2}$ & $.513$ & $.117$ & $.205$ & $.233$ & \cellcolor[HTML]{cccccc}{$.044$} & \cellcolor[HTML]{cccccc}{$-.367$} & \cellcolor[HTML]{cccccc}{$.004$} & \cellcolor[HTML]{cccccc}{$.550$} & $.119$ & $-.283$ \\ \hline
    \hline
    $A_{Comb.}$ & $.150$ & $.125$ & $.064$ & $.163$ & \cellcolor[HTML]{cccccc}{$.007$} & \cellcolor[HTML]{cccccc}{$-.250$} & \cellcolor[HTML]{cccccc}{$.001$} & \cellcolor[HTML]{cccccc}{$.438$} & $.092$ & $-.154$ \\ \hline
    \hline
    $N_{HS_1}$ & $.708$ & $-.067$ & $.423$ & $-.150$ & $.105$ & $.300$ & $.784$ & $.050$ & $.190$ & $.250$ \\ \hline
    $N_{HS_2}$ & $.774$ & $.050$ & $.350$ & $-.167$ & $.090$ & $.300$ & $.774$ & $-.050$ & $.411$ & $.150$ \\ \hline
    $N_{HF_1}$ & $.716$ & $.067$ & $.345$ & $-.167$ & $.067$ & $.333$ & $.597$ & $-.100$ & $.276$ & $.200$ \\ \hline
    $N_{HF_2}$ & $.528$ & $.117$ & $.419$ & $-.150$ & $.247$ & $.217$ & $.120$ & $-.267$ & $.175$ & $.250$ \\ \hline
    \hline
    $N_{Comb.}$ & $.632$ & $.042$ & $.075$ & $-.158$ & \cellcolor[HTML]{cccccc}{$.002$} & \cellcolor[HTML]{cccccc}{$.287$} & $.296$ & $-.092$ & \cellcolor[HTML]{cccccc}{$.018$} & \cellcolor[HTML]{cccccc}{$.212$} \\
    \hline
    \end{tabular}
    \caption[The results with factors combined.]{The results when we combine the measurements that focus on the same personality factor. The user's answer is combined with the reversed, inverse-polarity question for each question that focuses on a specific factor. We report the significance of the measurements ($\rho$) and their mean ($\mu$). A mean of 1 indicates that the majority chooses the sample with high polarity to represent the high perception, which is what we expect from a successful system. Columns depict personality factors, and the rows show the tasks. We report the p-values from two-tailed T-tests against the null of uniform randomness. We highlight statistically significant results with $p < 0.05$.}
    \label{tab:ttest-2}
\end{table}

Combining the user responses to questions measuring the same factor provides a clearer summary of the network's effect. Differences in conscientiousness within the network have a slight impact on perceptions of extraversion. The network's high conscientiousness is perceived as high extraversion. The network's effect on extraversion is reflected in a significant difference in perceptions of extraversion, with a lower impact on neuroticism and a slightly reversed effect on agreeableness. The model's high extraversion output is perceived as high in extraversion, moderately high in neuroticism, and slightly low in agreeableness. The network's effect on agreeableness perception is moderate, whereas the effect on extraversion perception is slightly reversed. The network's high agreeableness output is perceived as moderately high in agreeableness and slightly low in extraversion. The network's effect on neuroticism is limited; the high neuroticism output is perceived as slightly elevated on both extraversion and neuroticism.

\begin{figure*}[htbp]
    \centering
    \includegraphics[width=\linewidth]{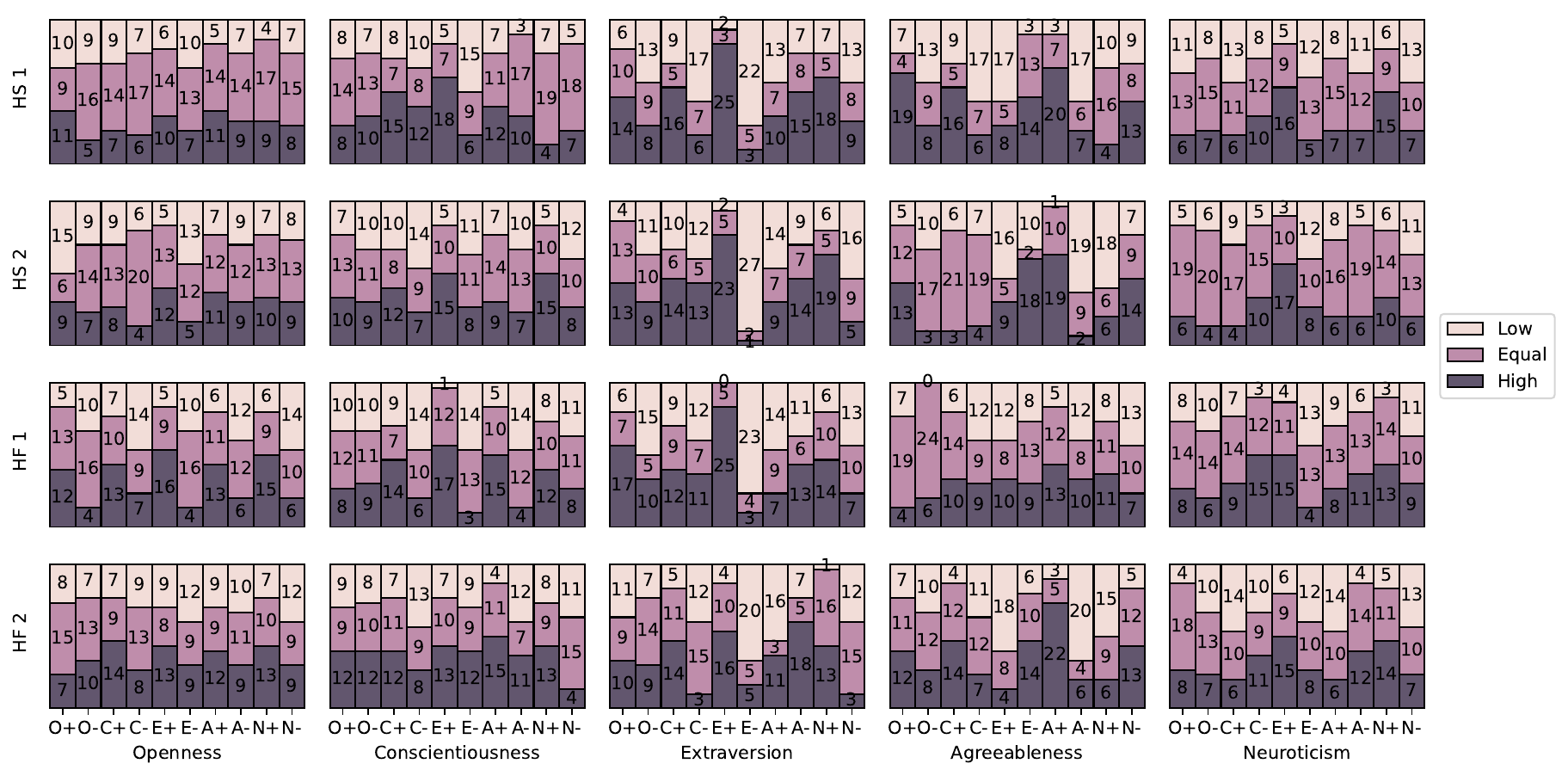}
    \caption[Bar plots of the user answers focusing on each question.]{Bar plots of the users' answers to the questions for each original motion (rows) and each personality factor focused by the network (columns). The values indicate the number of participants who chose each version.}
    \Description[Bar plots of the user answers focusing on each question.]{Bar plots of the user answers focusing on each question.}
    \label{fig:barplot-1}
\end{figure*}

Figure~\ref{fig:barplot-1} shows the number of participants who chose the \textit{Low}, \textit{Equal}, and \textit{High} answers for each original motion and personality factor combination. We report the numbers for each TIPI question, focusing on a factor's high or low polarity. We observe that, in general, the network's effect on the difference between original motions is similar. We expect the factor the network focuses on altering to yield more \textit{High} answers for the direct-scored questions ($+$) and more \textit{Low} answers for the reverse-scored questions ($-$).

\begin{figure*}[htbp]
    \centering
    \includegraphics[width=\linewidth]{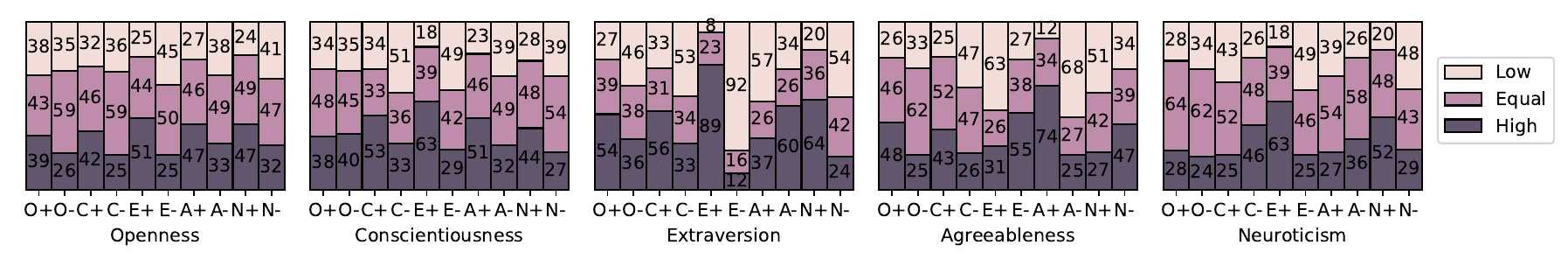}
    \caption[Bar plots of the user answers combining different motions.]{Bar plots of the users' answers to the questions for each personality factor focused by the network, combining the different original motions. The values indicate the number of participants who chose each version.}
    \Description[Bar plots of the user answers combining different motions.]{Bar plots of the user answers combining different motions.}
    \label{fig:barplot-2}
\end{figure*}

Figure~\ref{fig:barplot-2} depicts the results when the combined tasks utilize different motions. To this end, disregard the original motions and group the samples based on the factor the network focuses on altering. For example, all four tasks that focus on altering extraversion ($E_{HS_1}$, $E_{HS_2}$, $E_{HF_1}$, and $E_{HF_2}$) are combined as $E_{Comb.}$. We observe that the highest perceived difference is due to the changes in extraversion made by the network, followed by those in agreeableness.

\section{Conclusion}

We study personality expression in target-sensitive interpersonal animations. We first focus on identifying the effective motion parameters for personality estimation and expression to achieve a generalizable solution. Motion parameters enable the replication of various personality styles without altering the semantic action categories. As motion datasets with personality labels are scarce, we utilize crowdsourcing to introduce personality annotations to a subset of single-agent animations from well-known datasets. We select a subset of motion features that influence apparent personality traits by analyzing feature importance using the personality annotations.

Our interpersonal animation generation system uses two types of motion for training. The dyadic motion samples are used to train the semantic context of animation. Our model uses global joint positions for target-sensitive motion synthesis; as a result, interpersonal animations, such as handshaking, can be generated without losing interaction context. However, the use of joint positions may negatively impact body integrity. We use skeletal loss to enforce the initial limb measurements. We use dyadic animations and single-agent motion samples to introduce personality to our model. Since existing dyadic action datasets lack style variance, using single-agent samples with high style variance improves the expressiveness of the results. Our transformer-based model takes as input the current and previous poses of the secondary agent, the previous pose of the main agent, and the desired personality traits to generate the main agent's current pose.

We conduct a user study to evaluate various dyadic animations that express different personality traits. The results show that the system can significantly differ in perceived extraversion and agreeableness; however, its effects on openness, conscientiousness, and neuroticism are limited. Openness is generally considered a challenging factor to convey in brief sequences. The lack of speed variance in the system's output may explain the reduced effect on conscientiousness and neuroticism, which are closely related to speed and acceleration. We synthesize the main agent's current motion using the secondary agent's ground-truth poses from both previous and current frames, thereby limiting the generated poses. The personality-based variance is learned from the motion parameters, thereby reducing exaggeration. Consequently, the lack of variance in certain types of motion features, like animation speed, in the dyadic samples translates into a similar lack of variance in the generated samples. Future work can use personality-based augmentations to increase the variability of speed- and acceleration-related parameters.

We focus on single-trait differences, leaving the evaluation of the effect of combining factors for future study. For example, expressing the same polarity across multiple personality factors is expected to have an additive effect; however, factors can interact in interesting ways when some express high polarity while others reflect low polarity. Although our current model can generate such combinations, we leave their evaluation to future studies, as the variations yield too many combinations. A follow-up study focusing on this subject should consider the effect of all $3^5$ combinations, that is, low, neutral, or high traits for each of the five personality factors. Additionally, the magnitude of the target personality factors can be used on a larger scale. Currently, we limit the network's personality input to the extremes and the neutral to observe the maximum effect; when combining multiple factor expressions, the magnitude of the difference in each factor may need further adjustment.

We focused on simpler dyadic actions such as high-fiving and handshaking. Future work can include more complex categories, such as hugging. One major issue with such animations is that estimating the degrees of freedom in these actions is challenging without a rigid-body representation derived from skeletal data. For example, hugging mostly involves contact between the hands and the body, but the joint representations do not support this information. More complex data can be used for training, including the body's surface area, allowing the network to learn contact points in greater detail. Our system operates only on joint positions; however, a volumetric representation can yield higher-quality results. Rendering animations with stick figures is more forgiving, as small joint intersections are not very pronounced; in contrast, realistic rendering would undermine plausibility. For example, we currently do not focus on finger animations; therefore, the finger joints are omitted. Any realistic rendering applied to our results should also consider the finger positions.

Our interpersonal animation generation system focused on body motion; we did not include facial expressions or dialogue in the outputs we evaluated. Future studies can examine the interaction between expressive interpersonal animations and different facial expressions and dialogue choices. For example, while smiling positively affects personality perception, its influence can vary across dyadic interaction contexts. Smiling while handshaking can have a different effect than smiling while pushing someone. Testing such facial expressions also requires realistic rendering, which could affect the perceived quality of motion. For example, when rendered with simpler shapes, certain movement artifacts do not significantly affect perceived realism. However, due to an uncanny effect, small artifacts in the generated motion can negatively affect realism when rendered onto a realistic figure.

Rather than providing a comprehensive solution to apply personality to general motion, we examined the animation elements that communicate different personality traits in the context of interpersonal actions. The neural models trained for this work are fine-tuned on specific datasets and cannot be used directly with different representations. Since animation standards can vary dramatically, any motion recorded with a different setup or format requires conversion. Future work can also pursue a unified framework for adjusting generic human animations, enabling high-level parameters to be controlled seamlessly regardless of differences in format or size. For instance, such a system could create an expanding posture for the bodies of different skeletal configurations and sizes, training on semantic categories.

We hope our work and results inspire future work that aims for more enriched animations. Personality offers one way to control the expressive nature of human motion; however, other psychological concepts, such as emotions and mood, also provide similar tools. A final future research direction is to analyze the interaction between personality, emotion, and mood in the context of target-sensitive interpersonal animations.

\begin{acks}
This research is supported by the Scientific and Technological Research Council of Turkey (T\"{U}B\.{I}TAK) under Grant~No.~122E123. 
\end{acks}

\balance
\bibliographystyle{ACM-Reference-Format}
\bibliography{whole}
\end{document}